%% file: main.tex
\documentclass{article} 
\usepackage{iclr2027_conference,times}

\input{math_commands.tex}

\usepackage{algorithm}
\usepackage{algpseudocode}

\usepackage{hyperref}
\usepackage{url}

\usepackage{amsmath,amssymb,amsthm}
\usepackage{booktabs}
\usepackage{graphicx}
\usepackage{multirow}
\usepackage{colortbl}

\makeatletter
\renewcommand{\eqref}[1]{\textup{\tagform@{\ref{#1}}}}
\makeatother

\theoremstyle{plain}
\newtheorem{theorem}{Theorem}
\newtheorem{proposition}{Proposition}
\newtheorem{lemma}{Lemma}[section]
\newtheorem{corollary}{Corollary}[section]
\theoremstyle{definition}
\newtheorem{definition}{Definition}
\newtheorem{example}{Example}

\newcommand{\Pb}{\mathbb{P}}
\newcommand{\RLC}{R_{\mathrm{LC}}}
\newcommand{\RRC}{R_{\mathrm{RC}}}

\newcommand{\ncert}{n_{\mathrm{cert}}}

\newcommand{\Mcp}{M_{\mathrm{cp}}}
\newcommand{\Bern}{\operatorname{Bern}}
\newcommand{\KLdiv}{\operatorname{KL}}

\newcommand{\Ehist}{\mathcal{E}_{\mathrm{hist}}}

\newcommand{\DQ}{\mathcal{D}_Q}
\newcommand{\GQ}{\mathcal{G}_Q}

\title{Supervise What You Certify:\\ Stop-Harm Prediction for Early Stopping\\ in Reasoning Models}

\input{authors.tex}
\date{}
\iclrfinalcopy
\fancypagestyle{firstsubmission}{%
  \fancyhf{}
  \fancyhead[L]{\small\itshape Originally submitted to ICLR 2027 in September 2026.}
  \fancyfoot[C]{\thepage}
  
}
\hypersetup{hidelinks,pdftitle={Supervise What You Certify: Stop-Harm Prediction for Early Stopping in Reasoning Models}}

\begin{document}

\vspace*{-20pt}
\maketitle
\thispagestyle{firstsubmission}

\begin{abstract}
Reasoning models gain accuracy by generating long chains of thought, but incur
substantial inference cost and often continue reasoning after reaching a
correct answer. Early stopping aims to remove redundant computation while
limiting accuracy loss. Existing learned stoppers use supervision based on
current-answer correctness, answer agreement, or later answer stability. These
targets do not directly capture lost-correct events: stopping yields a wrong
answer although full reasoning would answer correctly. The probability of this event upper-bounds the accuracy drop, yet the loss used for certification differs from these supervision targets. We call this event \emph{stop harm} and introduce StopHarm to supervise it directly at each checkpoint, aligning the learning target with the policy loss at the actual stopping point. StopHarm
learns a lightweight predictor from paired stopping and full-reasoning outcomes
offline, and stops online when the predicted stop harm stays below a certified
threshold. Independent request-level certification bounds lost-correct
risk, guaranteeing an accuracy drop of at most $\alpha$ with confidence
$1-\delta$ under i.i.d. sampling. We prove that even Bayes-optimal proxy
predictions can discard stop-harm information that no score-only
post-processing can recover. Across three reasoning models and five benchmarks, StopHarm reduces generated tokens by \textbf{25.4--38.3\%} with average accuracy drops of only \textbf{0.27--0.73} points and \textbf{1.71--1.77$\times$} single-request speedups.
\end{abstract}

\section{Introduction}
\label{sec:intro}

Reasoning models gain accuracy by generating long chains of thought, but incur substantial inference cost. The benefit of additional computation varies across problems \citep{snell2025scaling}, and models often verify or re-derive solutions after reaching a correct answer \citep{chen2025do,caldarella2026thinkingpastanswerevaluating}. Early stopping targets this redundancy while limiting accuracy loss.

Using only the current prefix, a stopper decides at intermediate checkpoints whether to terminate reasoning and produce a final answer. Learned stoppers use several supervision targets: LYNX and BLADE learn current-answer correctness or prefix sufficiency \citep{akgül2025lynx,fu2026blade}; Thought Calibration includes agreement with the full-reasoning answer \citep{wu2025thought}; convergence-based supervision predicts later answer stability \citep{liu-wang-2025-answer}; and future-outcome supervision predicts whether the reasoning will eventually succeed \citep{afzal2025knowingsayingllmrepresentations}.

To limit accuracy loss, we take complete reasoning under a fixed decoding protocol as the reference. A \emph{lost-correct} event occurs when stopping yields a wrong answer although the reference answers correctly. Bounding its probability by $\alpha$ guarantees an accuracy drop of at most $\alpha$ \citep{dong2026learnstop}. Lost-correct risk depends on the joint stopping and reference outcomes, which these proxy targets need not capture. For example, two requests can both have wrong stopping answers while only one has a correct reference answer. Even LearnStop \citep{dong2026learnstop}, which certifies lost-correct risk, trains on current-answer correctness. When proxy scores omit risk distinctions relevant to stopping decisions, they can limit savings under the certified risk budget.

We call the lost-correct event at a checkpoint \emph{stop harm} and introduce \textbf{StopHarm} to supervise it directly. Under a consistent stop-and-answer protocol, its label at the actual stopping point equals the policy's request-level lost-correct loss (Proposition~\ref{prop:exact}), so the predictor learns the event that certification controls. Offline, StopHarm trains a lightweight predictor on paired stopping and reference outcomes from the same trajectory, keeping the reasoning model frozen; its objective supervises stop harm at every checkpoint and, through the lowest harmful score of each trajectory, at the request level. Online, it reads hidden states from normal decoding and stops when the predicted score stays below a certified threshold. Learn-then-Test certification on independent requests bounds the complete policy's lost-correct risk at $\alpha$ with confidence $1-\delta$ under i.i.d.\ sampling \citep{angelopoulos2022learntestcalibratingpredictive}.

Even Bayes-optimal scores for current correctness, answer agreement, later answer stability, and reference success, taken together, can assign identical values to groups with different stop-harm probabilities; no score-only post-processing recovers this distinction (Theorem~\ref{thm:gap}). For a fixed checkpoint distribution and risk--compute trade-off, this information has positive decision value precisely when states sharing proxy scores and cost information require opposite optimal actions with positive probability (Theorem~\ref{thm:value}). When this value exceeds a prediction-error penalty that depends on the learned score only through its ordering of checkpoints, a threshold on the learned StopHarm score achieves higher local utility than every controller restricted to those scores and cost information (Theorem~\ref{thm:learned}).

\begin{figure}[t]
\centering
\includegraphics[width=0.90\textwidth,trim=0 72bp 0 0,clip]{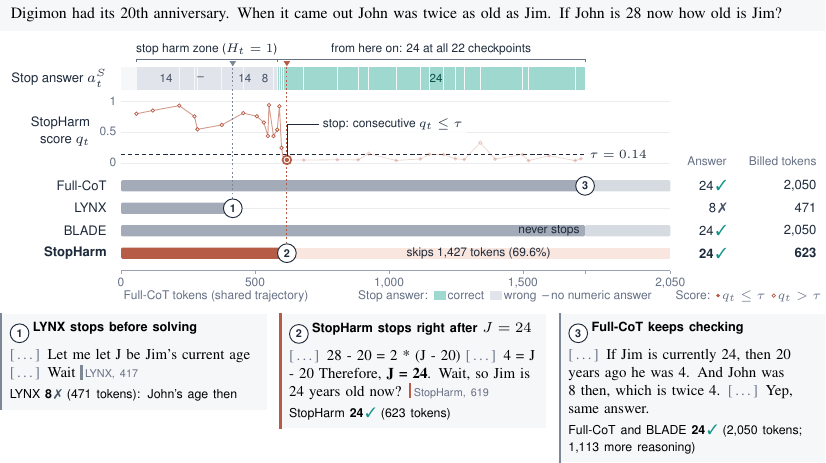}
\caption{Qwen3-14B on GSM8K test question 1188; the stop-answer strip and faded post-stop scores are retrospective. LYNX stops early and answers 8, losing Full-CoT's correct 24. StopHarm answers 24 once the reasoning establishes $J=24$, with 69.6\% fewer billed tokens than Full-CoT.}
\label{fig:case-2}
\vspace{-6pt}
\end{figure}

A held-out trajectory, selected after inspecting test outcomes, illustrates a premature stop and continued reasoning after the correct answer is available (Figure~\ref{fig:case-2}).

\begin{figure}[t]
\centering
\includegraphics[width=0.95\textwidth]{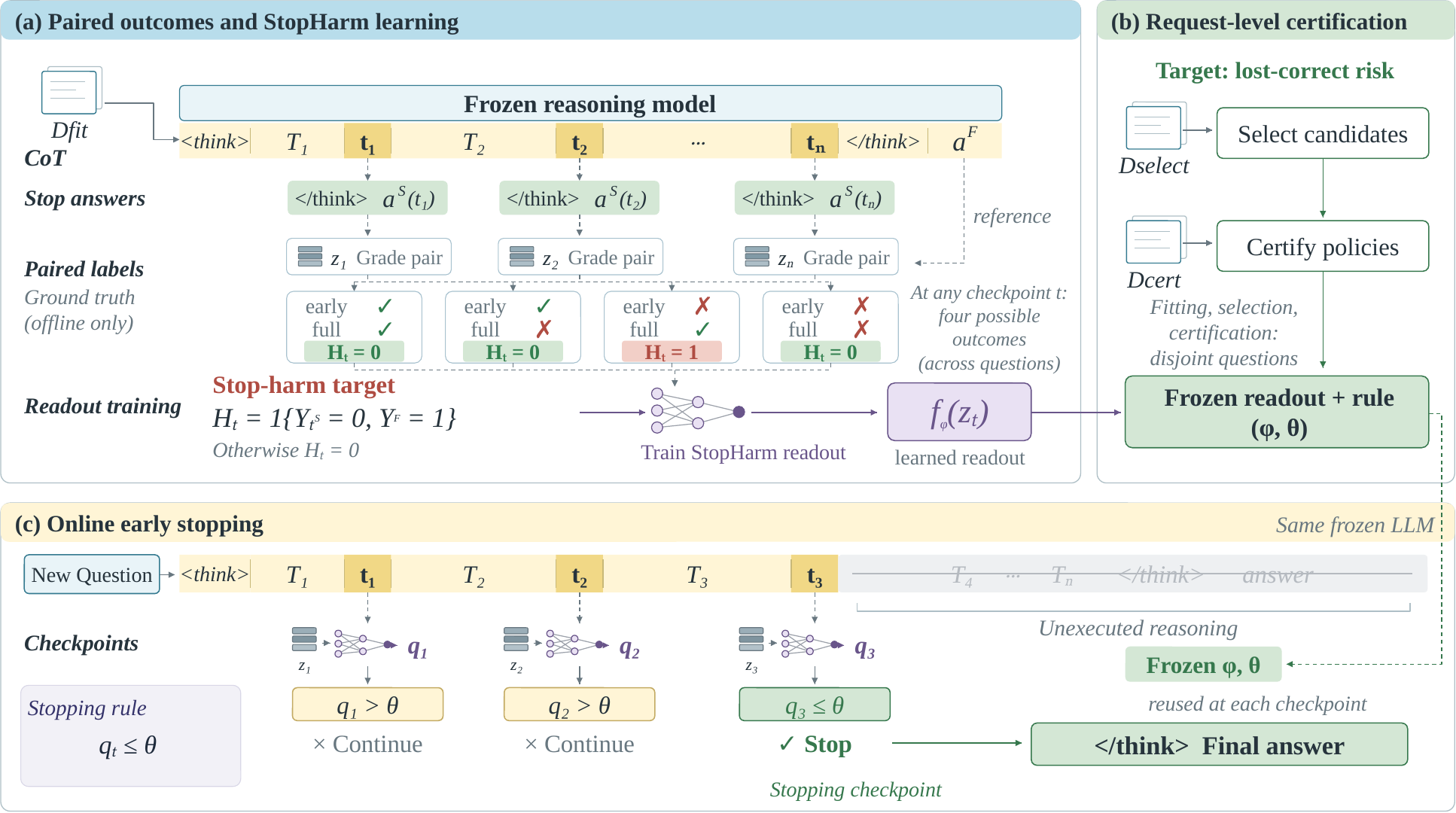}
\caption{Overview of StopHarm.}
\label{fig:framework}
\vspace{-6pt}
\end{figure}

Our contributions are threefold:
\begin{itemize}
\item \textbf{Supervision of the certified loss.} We derive supervision from the policy's lost-correct loss at both the checkpoint and the request level, linking direct stop-harm prediction to causal stopping and independent request-level certification.
\item \textbf{Information gaps and decision value.} We prove that Bayes-optimal proxy scores can omit stop-harm information and establish when direct supervision improves local utility despite prediction error.
\item \textbf{Computational gains and mechanism validation.} StopHarm saves 25.4--38.3\% of generated tokens with average accuracy drops below one point, and harm supervision better separates recoverable errors from reference failures, saving more where the reference fails.
\end{itemize}

\section{Problem Formulation}
\label{sec:problem}

Fix a reasoning model, a decoding protocol with budget $B$, and a grader.
The reference process $F$ completes generation without early stopping. At
checkpoint $t$, after $n_t$ reasoning tokens, a policy either invokes a fixed
stop-and-answer protocol $S$, or continues to the next checkpoint and decides
again. Let $Y^F,Y_t^S\in\{0,1\}$ denote reference and stopping-answer
correctness. Labeling and deployment use the same answering protocols.

A policy $\pi$ uses the decoding history available at each checkpoint. It
returns the stopping answer at its stopping time $\tau$, or the reference answer
if no stop occurs, with correctness $Y^\pi$. Its generated-token cost is
$C(\pi)=n_\tau+\ell_\tau^S$ upon stopping, where $\ell_\tau^S$ counts generated
answer tokens, and the full reference generation cost otherwise. We seek
\begin{equation}
\min_{\pi\in\Pi}\E[C(\pi)]\quad\text{subject to}\quad
\RLC(\pi)=\Pb(Y^F=1,Y^\pi=0)\le\alpha,
\label{eq:objective}
\end{equation}
where $\Pi$ contains policies using only the available history.
Since $\operatorname{Acc}(\pi)=\operatorname{Acc}(F)-\RLC(\pi)+\RRC(\pi)$,
with $\RRC(\pi)=\Pb(Y^F=0,Y^\pi=1)$ reported separately, this constraint bounds
the accuracy drop by $\alpha$ \citep{dong2026learnstop}.

\begin{definition}[Stop harm]
\label{def:stopharm}
The stop-harm label at checkpoint $t$ is $H_t=Y^F(1-Y_t^S)$.
\end{definition}

\begin{proposition}[Supervision at the stopping checkpoint]
\label{prop:exact}
Let $A_{\pi,t}=\mathbf1\{\tau=t\}$. For every request run,
\begin{equation}
\mathbf1\{Y^F=1,Y^\pi=0\}=\sum_t A_{\pi,t}H_t,
\qquad \RLC(\pi)=\E\sum_t A_{\pi,t}H_t.
\label{eq:exact}
\end{equation}
\end{proposition}
At the stopping checkpoint, the stop-harm label equals the request's
lost-correct loss, so StopHarm supervises at every checkpoint the event that
certification controls. See appendix~\ref{app:firsthit} for proof.

\section{Method}
\label{sec:method}

StopHarm derives each component from Proposition~\ref{prop:exact}: a probe
predicts the stop-harm event from decoding features, its objective supervises
this event at the checkpoint and request levels, and certification tests request-level loss.
Figure~\ref{fig:framework} shows training, certification, and online execution.

\subsection{Stop-harm probe and training objective}
\label{sec:predictor}

Offline, StopHarm completes each training reference trajectory and executes $S$
at every checkpoint of that trajectory, pairing each stopping outcome with the
reference outcome it would forgo to obtain $H_t$. It trains a small MLP on
these labels while keeping the reasoning model frozen. Following the
hidden-state read-out approach of semantic entropy probes
\citep{kossen2024semanticentropyprobesrobust}, the online probe reads features
from the ongoing decoding process. It maps $Z_t$ through two hidden layers of
widths 128 and 32 to a logit $a_t$, with stop-harm score
$q_t=f_\phi(Z_t)=\sigma(a_t)$.

For a minibatch $\mathcal M$ of complete training trajectories with at least
one checkpoint, let $K_i$ be the checkpoint count of trajectory $i$,
$\mathcal T_i^+=\{t:H_{it}=1\}$ its harmful checkpoints, and
$\mathcal M_+=\{i\in\mathcal M:\mathcal T_i^+\ne\varnothing\}$. We minimize
\begin{equation}
\widehat{\mathcal L}=
\underbrace{\frac1{|\mathcal M|}\sum_{i\in\mathcal M}\frac1{K_i}
\sum_{t=1}^{K_i}\ell_{\rm BCE}(H_{it},q_{it})}_{\widehat{\mathcal L}_{\rm pt}}
+\rho\underbrace{\frac1{|\mathcal M_+|}\sum_{i\in\mathcal M_+}
\log\bigl(1+e^{-m_i}\bigr)}_{\widehat{\mathcal L}_{\rm traj}},
\label{eq:loss}
\end{equation}
where the trajectory term is zero when $\mathcal M_+$ is empty, and
\begin{equation}
m_i=-\beta\log\Bigl(\frac1{|\mathcal T_i^+|}\sum_{t\in\mathcal T_i^+}
e^{-a_{it}/\beta}\Bigr),
\qquad \rho=1,\quad\beta=0.5.
\label{eq:softmin}
\end{equation}

The pointwise term learns stop harm at the checkpoint level. It is the
empirical cross-entropy under the request-balanced checkpoint distribution
$\nu$, which samples a request with at least one checkpoint and then one of its
checkpoints uniformly, so each request carries equal total weight; its Bayes
predictor is $\Pb_\nu(H=1\mid Z)$ (Table~\ref{tab:targets}). Reference-failed
trajectories contribute negative pointwise labels, distinguishing an incorrect
stopping answer from the loss of a correct reference answer.

The trajectory term acts at the request level. The policy stops only at a
checkpoint with $q_t\le\theta$ (Section~\ref{sec:firsthit}), so by
Proposition~\ref{prop:exact} request $i$ can incur stop harm only if
$\min_{t\in\mathcal T_i^+}q_{it}\le\theta$: the request is protected at every
threshold below its lowest harmful score. The normalized soft-min $m_i$ lies
between the minimum and the mean of the harmful logits and concentrates its
gradient on the lowest ones, so the trajectory term raises the scores that
determine this protection.

At paragraph checkpoints, $Z_t$ contains the last-token hidden state from one
intermediate decoder layer and six scalars: $n_t$, $\log(1+n_t)$, the checkpoint
gap, mean top-20 normalized token entropy over the most recent eight decoding
steps, $\|\Delta h_t\|_2$, and $\cos(h_t,\Delta h_t)$, where
$\Delta h_t=h_t-h_{t-1}$. Features use only the available decoding history;
standardization and model-specific settings are given in
Appendix~\ref{app:experiments}.

\begin{table}[t]
\caption{Supervision targets and their Bayes-optimal predictions under
checkpoint-level cross-entropy on $\nu$; method-specific label constructions
may differ.}
\label{tab:targets}
\centering
\small
\begin{tabular}{@{}lll@{}}
\toprule
Supervision target & Label $U$ & Bayes-optimal prediction\\
\midrule
Current correctness / sufficiency & $1-Y^S$ & $\Pb(Y^S=0\mid Z)$\\
Agreement of current and reference outputs & $\mathbf{1}\{a^S\ne a^F\}$ & $\Pb(a^S\ne a^F\mid Z)$\\
Stability of later answers & later answer switch occurs & $\Pb(\text{later switch}\mid Z)$\\
Final reference outcome & $Y^F$ & $\Pb(Y^F=1\mid Z)$\\
StopHarm & $Y^F(1-Y^S)$ & $\Pb(Y^S=0,\,Y^F=1\mid Z)$\\
\bottomrule
\end{tabular}
\end{table}

\subsection{Stopping and risk certification}
\label{sec:firsthit}
\label{sec:cert}

At each checkpoint, the policy tests $q_t\le\theta$ and applies a fixed
confirmation rule to these tests (Section~\ref{sec:exp-setup}); it stops at a
checkpoint that passes the test and answers there with $S$.
Training and development data fix the probe, the threshold grid, and the
testing order. On independent calibration requests, fixed-sequence
Learn-then-Test \citep{angelopoulos2022learntestcalibratingpredictive} tests the
cumulative request-level harm envelope of the ordered candidate policies. Among
the certified prefix and the reference fallback, we select the policy with the
lowest calibration generation cost. Under consistent protocols and i.i.d.\
calibration and deployment requests, this procedure yields
$\RLC(\widehat\pi)\le\alpha$ with probability at least $1-\delta$.
Appendix~\ref{app:cert} specifies the envelope, tie-breaking rule, and proof.
The guarantee holds for the distribution that the calibration requests
represent. Because certification conditions on the frozen probe,
recertifying only the threshold on target-domain requests restores it for a
new task, and direct transfer keeps the lost-correct risk within a
density-ratio factor of $\alpha$ (Appendix~\ref{app:shift}).

\section{Theoretical Analysis}
\label{sec:theory}

We establish when supervising stop harm provides information that proxy scores
lose, when that information changes stopping decisions, and how prediction
error limits its value. Condition on training and fix the request-balanced
checkpoint distribution $\nu$ of Section~\ref{sec:predictor}. All predictors
share $Z$; write $\eta(Z)=\Pb_\nu(H=1\mid Z)$ and take expectations under $\nu$.
Full proofs are in Appendix~\ref{app:proofs}.

\subsection{Information lost by proxy scores}
\label{sec:theory-info}

Let $Q=Q(Z)$ be a fixed proxy score or score vector. Any recalibration or
stop-harm predictor reading only $Q$ is a map $\psi(Q)$.

\begin{theorem}[Stop-harm information gap]
\label{thm:gap}
The best score-only approximation satisfies
\begin{equation}
\inf_\psi\E[(\eta-\psi(Q))^2]
=\E[\operatorname{Var}(\eta\mid Q)]=:\DQ.
\label{eq:gap}
\end{equation}
It is attained by $\Pb(H=1\mid Q)$, and $\DQ=0$ exactly when $\eta$ is
almost surely a function of $Q$. The corresponding excess log loss is
$I(H;Z\mid Q)$.
\end{theorem}

Score-only post-processing averages risks within each score group; it cannot
recover distinctions lost by $Q$. Even the four Bayes-optimal proxy predictions
in Table~\ref{tab:targets} can coincide while $\eta$ differs: Appendix~\ref{app:example}
constructs equally likely groups with $\eta=0.1$ and $0.2$, giving $\DQ=1/400$.
StopHarm's pointwise term instead has $\eta$ as its Bayes predictor
(Lemma~\ref{lem:bayes}), directly supervising these distinctions.

\subsection{When information changes the decision}
\label{sec:theory-decision}

Relative to completing $F$, stopping saves expected computation $b(Z)>0$, with
$\E[b]<\infty$, and loses a correct reference answer with probability
$\eta(Z)$. For risk price $\lambda>0$, the local utility of a stopping rule
$s(Z)\in[0,1]$ and its maximizer are
\begin{equation}
J_\lambda(s)=\E[(b-\lambda\eta)s],\qquad
s^*(Z)=\mathbf1\{\eta(Z)<b(Z)/\lambda\},
\label{eq:utility}
\end{equation}
the Lagrangian form of maximizing $\E[bs]$ subject to $\E[\eta s]\le\alpha$.
StopHarm's test $q_t\le\theta$ has this form for constant $b$, with $\theta$ in
the role of $b/\lambda$. Both controllers below observe $b$.

\begin{theorem}[Decision value of stop-harm information]
\label{thm:value}
Let $J_Z^*$ and $J_V^*$ be the optimal utilities over all measurable, possibly
randomized rules observing $Z$ and $V=(Q,b)$, respectively. Then
$\GQ(\lambda):=J_Z^*-J_V^*\ge0$, with strict inequality exactly when, on a set
of $V$ of positive probability, both
$\Pb(\eta<b/\lambda\mid V)>0$ and $\Pb(\eta>b/\lambda\mid V)>0$.
\end{theorem}

Thus omitted risk information has value precisely when it separates strictly
opposite optimal actions within the same proxy-and-cost group; $\DQ>0$ alone
does not suffice. In the example above, $b=1$ and $\lambda=20/3$ place the boundary
at $0.15$: stopping only in the low-risk group gives $\GQ=1/6$; under the
risk budget $\alpha=1/20$, distinguishing the two groups raises the attainable
savings from $1/3$ to $1/2$ (Appendix~\ref{app:example}).

\subsection{Realizing the value with a learned score}
\label{sec:theory-learning}

For any learned score $f$ taking values in $(0,1)$, define its population pointwise excess
cross-entropy as
$\mathcal E_{\mathrm{pt},\nu}(f)
=\E[\ell_{\rm BCE}(H,f(Z))-\ell_{\rm BCE}(H,\eta(Z))]$.

\begin{theorem}[Local utility of the learned rule]
\label{thm:learned}
For $s_f(Z)=\mathbf1\{f(Z)<b(Z)/\lambda\}$, using natural logarithms,
\begin{equation}
J_\lambda(s_f)-J_V^*
\ge\GQ(\lambda)-\lambda\sqrt{\mathcal E_{\mathrm{pt},\nu}(f)/2}.
\label{eq:lowerbound}
\end{equation}
\end{theorem}

The learned rule outperforms every proxy-and-cost controller when the
information value exceeds this prediction-error penalty. The bound applies to
any trained score; it does not assume that the combined objective in
Eq.~\eqref{eq:loss} is a proper probability loss.

For constant $b$, a nondecreasing map $\psi$ makes $s_{\psi\circ f}$ a threshold
rule on $f$. Hence the supremum utility over thresholds satisfies the same bound
with $\mathcal E^{\uparrow}_{\nu}(f)
:=\inf_{\psi\,\mathrm{nondecreasing}}\mathcal E_{\mathrm{pt},\nu}(\psi\circ f)$
(Corollary~\ref{cor:order}). This error depends only on score ordering, including
ties, linking the bound to StopHarm's threshold rule without requiring raw-score
calibration. By Theorem~\ref{thm:gap}, no post-processing of $Q$
recovers $\eta$ when $\DQ>0$; for the StopHarm score, the bound requires only
that a monotone post-processing of $f$ approximate $\eta$. In the one-checkpoint
example, the combined objective has an
optimal StopHarm score strictly increasing in $\eta$, so
$\mathcal E^{\uparrow}_{\nu}=0$ and a threshold realizes the full decision value;
the optimal proxy scores still coincide.

\paragraph{From local value to deployment.}
\label{sec:theory-firsthit}
Theorems~\ref{thm:value} and~\ref{thm:learned} evaluate one stopping decision
under $\nu$ against completing $F$, and the order-invariant bound refers to the
best threshold. Along a trajectory, harm requires a harmful checkpoint at or
below $\theta$, motivating the trajectory term of Section~\ref{sec:predictor}.
Appendix~\ref{app:firsthit} bounds the error of risk estimates at adaptively
selected stopping checkpoints and stopping-time divergence under shared
execution logic, and independent request-level certification bounds the
deployed policy's risk (Proposition~\ref{prop:cert}).

\section{Experiments}
\label{sec:experiments}

\subsection{Experimental setup}
\label{sec:exp-setup}

\paragraph{Models, data, and evaluation protocol.}
We use Qwen3-4B, DeepSeek-R1-Distill-Qwen-7B (DeepSeek-7B), and Qwen3-14B,
with frozen model parameters. All stopping methods use 1{,}400 training and
700 calibration questions from the Hendrycks MATH training split; model
selection uses only the training set. We evaluate the frozen policies on
MATH500, GSM8K, AIME~2024, AIME~2025, and GPQA Diamond
(Appendix~\ref{app:exp-protocol}).
Calibration and MATH500 share the MATH distribution, so
Proposition~\ref{prop:cert} applies to MATH500 directly; the other four
benchmarks test direct transfer of one frozen policy without target-domain
data. Section~\ref{sec:exp-transfer} evaluates recertification on a new task.
Full-CoT defines the reference process $F$. Within each model, methods share
the test questions, reference trajectories, stop-and-answer protocol $S$,
and grader $G$. Accuracy and cost are computed at each policy's actual
answer endpoint.
Appendix~\ref{app:exp-grading} repeats the MATH500 comparison under a grader
that accepts mathematically equivalent answers.

\paragraph{Baselines.}
We compare with Thought Calibration (TC; \citealp{wu2025thought}), LYNX
\citep{akgül2025lynx}, and BLADE \citep{fu2026blade}. Their supervision
targets are current correctness or answer agreement, forced-answer
correctness, and prefix sufficiency, respectively. We retain each method's
checkpoint, probe, and calibration procedure, and report the two TC
variants separately (Appendix~\ref{app:exp-baselines}).
We also evaluate LearnStop \citep{dong2026learnstop}, which predicts
current-answer correctness from trial-answer features and certifies
lost-correct risk.
StopHarm follows
Section~\ref{sec:cert} with $\delta=0.05$ and default $\alpha=0.05$.

\subsection{Risk--cost trade-off}
\label{sec:exp-tradeoff}

\begin{table}[t]
\caption{Risk--cost comparison under MATH-source training. Acc. is accuracy
(\%); TR is token reduction relative to the matched Full-CoT run (\%).
Average gives benchmarks equal weight.}
\label{tab:main}
\centering
\definecolor{tabHead}{HTML}{E3EDF1}
\definecolor{tabSub}{HTML}{F1F6F8}
\definecolor{tabBase}{HTML}{F0F2F3}
\definecolor{tabAccent}{HTML}{E6F3EF}
\definecolor{tabInk}{HTML}{145B54}
\footnotesize
\setlength{\tabcolsep}{1.7pt}
\renewcommand{\arraystretch}{1.16}
\begin{tabular}{@{}cl@{\hspace{7pt}}rr@{\hspace{8pt}}rr@{\hspace{8pt}}rr@{\hspace{8pt}}rr@{\hspace{8pt}}rr@{\hspace{8pt}}rr@{}}
\toprule
\rowcolor{tabHead}
 & & \multicolumn{2}{c}{\textbf{GSM8K}} &
\multicolumn{2}{c}{\textbf{MATH500}} &
\multicolumn{2}{c}{\textbf{AIME 2024}} &
\multicolumn{2}{c}{\textbf{AIME 2025}} &
\multicolumn{2}{c}{\textbf{GPQA D.}} &
\multicolumn{2}{c}{\textbf{Average}} \\
\rowcolor{tabSub}
\textbf{Model} & \textbf{Method} &
\textbf{Acc.} & \textbf{TR\%} &
\textbf{Acc.} & \textbf{TR\%} &
\textbf{Acc.} & \textbf{TR\%} &
\textbf{Acc.} & \textbf{TR\%} &
\textbf{Acc.} & \textbf{TR\%} &
\textbf{Acc.} & \textbf{TR\%} \\
\midrule
\rowcolor{tabBase}
\multirow{7}{*}{\rotatebox[origin=c]{90}{\textcolor{tabInk}{\bfseries Qwen3-4B}}} & \textbf{Full-CoT} & 94.5 & 0.00 & 91.8 & 0.00 & 60.0 & 0.00 & 53.3 & 0.00 & 56.1 & 0.00 & 71.2 & 0.00 \\
 & TC$_{\mathrm{Correct}}$ & 94.0 & 11.33 & 89.0 & 21.81 & 46.7 & 13.24 & 50.0 & 7.25 & 48.0 & 45.40 & 65.5 & 19.81 \\
 & TC$_{\mathrm{Consistent}}$ & 93.3 & 25.03 & 89.6 & 14.24 & 56.7 & 5.50 & 53.3 & 1.04 & 53.5 & 10.16 & 69.3 & 11.19 \\
 & LYNX & 94.0 & 24.46 & 88.8 & 33.51 & 56.7 & 11.52 & 50.0 & 23.50 & 56.1 & 0.00 & 69.1 & 18.60 \\
 & BLADE & 92.2 & 56.27 & 88.8 & 32.90 & 50.0 & 23.41 & 50.0 & 20.85 & 56.1 & 5.05 & 67.4 & 27.70 \\
 & LearnStop & 93.6 & 18.71 & 86.0 & 18.47 & 56.7 & 3.40 & 53.3 & 1.60 & 42.9 & 74.76 & 66.5 & 23.39 \\
\rowcolor{tabAccent}
 & \textcolor{tabInk}{\bfseries StopHarm} & 93.8 & 55.67 & 89.2 & 24.50 & 60.0 & 6.78 & 53.3 & 5.86 & 58.1 & 34.08 & 70.9 & 25.38 \\
\midrule
\rowcolor{tabBase}
\multirow{7}{*}{\rotatebox[origin=c]{90}{\textcolor{tabInk}{\bfseries DeepSeek-7B}}} & \textbf{Full-CoT} & 91.6 & 0.00 & 92.4 & 0.00 & 50.0 & 0.00 & 40.0 & 0.00 & 38.4 & 0.00 & 62.5 & 0.00 \\
 & TC$_{\mathrm{Correct}}$ & 91.8 & 15.56 & 87.0 & 12.52 & 50.0 & 6.74 & 40.0 & 9.32 & 43.9 & 19.59 & 62.6 & 12.75 \\
 & TC$_{\mathrm{Consistent}}$ & 91.4 & 12.35 & 85.2 & 11.91 & 50.0 & 8.20 & 43.3 & 9.47 & 42.9 & 26.20 & 62.6 & 13.63 \\
 & LYNX & 90.5 & 40.77 & 86.4 & 28.22 & 46.7 & 3.59 & 36.7 & 11.45 & 39.4 & 11.10 & 59.9 & 19.03 \\
 & BLADE & 89.8 & 54.63 & 87.0 & 27.14 & 46.7 & 3.19 & 33.3 & 12.76 & 39.9 & 12.77 & 59.4 & 22.10 \\
 & LearnStop & 88.6 & 56.76 & 85.6 & 30.57 & 50.0 & 9.71 & 36.7 & 4.19 & 42.4 & 27.18 & 60.6 & 25.68 \\
\rowcolor{tabAccent}
 & \textcolor{tabInk}{\bfseries StopHarm} & 91.1 & 54.26 & 87.0 & 33.95 & 46.7 & 30.93 & 36.7 & 34.44 & 49.5 & 38.08 & 62.2 & 38.33 \\
\midrule
\rowcolor{tabBase}
\multirow{7}{*}{\rotatebox[origin=c]{90}{\textcolor{tabInk}{\bfseries Qwen3-14B}}} & \textbf{Full-CoT} & 96.2 & 0.00 & 91.8 & 0.00 & 66.7 & 0.00 & 60.0 & 0.00 & 63.6 & 0.00 & 75.7 & 0.00 \\
 & TC$_{\mathrm{Correct}}$ & 94.1 & 40.84 & 86.0 & 21.65 & 63.3 & 3.79 & 60.0 & 9.83 & 56.1 & 60.26 & 71.9 & 27.27 \\
 & TC$_{\mathrm{Consistent}}$ & 94.4 & 36.86 & 89.0 & 11.96 & 60.0 & 8.94 & 56.7 & 10.70 & 59.6 & 18.69 & 71.9 & 17.43 \\
 & LYNX & 94.8 & 30.53 & 88.0 & 37.39 & 66.7 & 16.41 & 60.0 & 16.38 & 63.6 & 2.49 & 74.6 & 20.64 \\
 & BLADE & 96.2 & 18.93 & 90.2 & 32.89 & 60.0 & 28.37 & 53.3 & 27.60 & 61.6 & 21.40 & 72.3 & 25.84 \\
 & LearnStop & 95.5 & 26.93 & 85.0 & 29.23 & 56.7 & 15.42 & 60.0 & 5.22 & 49.5 & 69.59 & 69.3 & 29.28 \\
\rowcolor{tabAccent}
 & \textcolor{tabInk}{\bfseries StopHarm} & 95.5 & 47.33 & 87.8 & 29.35 & 66.7 & 6.25 & 60.0 & 4.94 & 64.7 & 45.66 & 74.9 & 26.71 \\
\bottomrule
\end{tabular}
\vspace{-6pt}
\end{table}

Table~\ref{tab:main} shows that StopHarm saves 25.4\%, 38.3\%, and 26.7\%
of tokens on Qwen3-4B, DeepSeek-7B, and Qwen3-14B, respectively, for average
accuracy losses of only 0.3, 0.3, and 0.7 points relative to Full-CoT. Its
operating point lies on the accuracy--token Pareto frontier among tested
methods for each model. At similar savings on the Qwen models, BLADE has
3.5 and 2.7 points lower accuracy; on DeepSeek-7B, the largest baseline
saving is 25.7\% (LearnStop), versus 38.3\% for StopHarm.
On Qwen3-14B/GSM8K, both LearnStop and StopHarm attain 95.5\% accuracy, but
StopHarm saves 47.33\% of tokens versus 26.93\% for LearnStop. On GPQA
Diamond, StopHarm saves 34.1--45.7\% while exceeding Full-CoT accuracy for
all three models. On AIME, it preserves Full-CoT accuracy for both Qwen
models with smaller savings (4.9--6.8\%). This pattern is consistent with
stopping reference failures early while retaining computation where a
reference success is at risk. Sections~\ref{sec:exp-controlled}
and~\ref{sec:exp-mechanism} test this supervision-target explanation.

\subsection{Risk-budget control of accuracy and latency}
\label{sec:exp-speed}

\begin{figure}[t]
\centering
\includegraphics[width=0.95\textwidth]{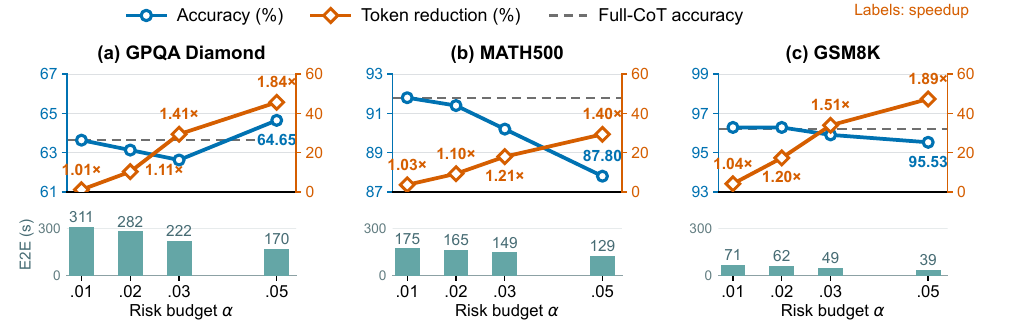}
\caption{Risk-budget sweep for Qwen3-14B: full-test accuracy, generated-token
reduction with measured speedups, and weighted end-to-end seconds per request
(Full-CoT: 313.7, 180.8, 74.4\,s).}
\label{fig:speed-scan}
\vspace{-12pt}
\end{figure}

Without retraining, raising $\alpha$ from 0.01 to 0.05 on Qwen3-14B
(Figure~\ref{fig:speed-scan}) monotonically increases the measured speedup from
1.01--1.04$\times$ to 1.40--1.89$\times$, with the accuracy decrease below
$\alpha$ throughout. Probing and answer-handoff overheads are negligible: the
latency reduction tracks the token reduction within 0.6 points. The added
savings concentrate on GSM8K and GPQA Diamond, where many stops are harm-free;
on GPQA Diamond, StopHarm is 1.84$\times$ faster than Full-CoT and more
accurate. At the operating points of Table~\ref{tab:main}, StopHarm attains
1.71--1.77$\times$ single-request speedups on the same three benchmarks, above
every timed baseline (at most 1.60$\times$; Appendix~\ref{app:exp-speed}).
Under vLLM continuous batching, StopHarm also raises saturated throughput by
2.21--2.37$\times$ (Appendix~\ref{app:exp-batching}).

\subsection{Controlled comparison of supervision targets}
\label{sec:exp-controlled}

We test the supervision-target explanation by ablating four design choices of
StopHarm, starting with the \textbf{supervision target}. Correctness,
Consistency, and Last-switch use the three proxy targets in
Table~\ref{tab:targets} but share the model-specific reference trajectories,
checkpoints, features, predictor architecture, loss, and training budget of the
frozen StopHarm probe from Table~\ref{tab:main}. Harm supervision unlocks
savings that these proxies forgo (Table~\ref{tab:controlled}): on DeepSeek-7B,
StopHarm saves 38.3\% rather than 18.0--25.6\% of tokens while losing 0.28
rather than 2.45--3.29 points, and on Qwen3-14B, the proxies stay within 0.52
points of Full-CoT only by saving 4.1--9.5\%, against 26.7\% for StopHarm at a
0.73-point decrease. The gap peaks on GPQA Diamond, where Full-CoT often fails:
StopHarm saves 38.1\% and 45.7\% of tokens, against at most 15.6\% and 7.2\%,
and gains the most accuracy.

\begin{table*}[t]
\caption{Supervision-target comparison under each model's frozen MATH-source configuration.}
\label{tab:controlled}
\centering
\definecolor{tabHead}{HTML}{E3EDF1}
\definecolor{tabSub}{HTML}{F1F6F8}
\definecolor{tabBase}{HTML}{F0F2F3}
\definecolor{tabAccent}{HTML}{E6F3EF}
\definecolor{tabInk}{HTML}{145B54}
\footnotesize
\setlength{\tabcolsep}{1.0pt}
\renewcommand{\arraystretch}{1.16}
\begin{tabular}{@{}cl@{\hspace{3pt}}rr@{\hspace{2.5pt}}rr@{\hspace{2.5pt}}rr@{\hspace{2.5pt}}rr@{\hspace{2.5pt}}rr@{\hspace{2.5pt}}rr@{\hspace{2.5pt}}rr@{}}
\toprule
\rowcolor{tabHead}
 & & \multicolumn{2}{c}{\textbf{GSM8K}} &
\multicolumn{2}{c}{\textbf{MATH500}} &
\multicolumn{2}{c}{\textbf{AIME 2024}} &
\multicolumn{2}{c}{\textbf{AIME 2025}} &
\multicolumn{2}{c}{\textbf{GPQA D.}} &
\multicolumn{2}{c}{\textbf{Average}} \\
\rowcolor{tabSub}
\textbf{Model} & \textbf{Target} &
\textbf{$\Delta$Acc.} & \textbf{Red\%} &
\textbf{$\Delta$Acc.} & \textbf{Red\%} &
\textbf{$\Delta$Acc.} & \textbf{Red\%} &
\textbf{$\Delta$Acc.} & \textbf{Red\%} &
\textbf{$\Delta$Acc.} & \textbf{Red\%} &
\textbf{$\Delta$Acc.} & \textbf{Red\%} \\
\midrule
\rowcolor{tabBase}
\cellcolor{white} & Correctness & $-2.65$ & $46.27$ & $-5.00$ & $25.84$ & $-3.33$ & $6.73$ & $-3.33$ & $5.89$ & $+1.52$ & $5.24$ & $-2.56$ & $17.99$ \\
\cellcolor{white} & Consistency & $-1.90$ & $54.92$ & $-6.20$ & $30.76$ & $-3.33$ & $13.78$ & $-3.33$ & $13.18$ & $+2.53$ & $15.23$ & $-2.45$ & $25.57$ \\
\cellcolor{white} & Last-switch & $-2.58$ & $57.29$ & $-5.40$ & $26.92$ & $-6.67$ & $13.06$ & $-3.33$ & $5.40$ & $+1.52$ & $15.64$ & $-3.29$ & $23.66$ \\
\rowcolor{tabAccent}
\cellcolor{white}\multirow{-4}{*}{\rotatebox[origin=c]{90}{\textcolor{tabInk}{\scriptsize\bfseries\shortstack[c]{DeepSeek\\7B}}}} & \textcolor{tabInk}{\bfseries StopHarm} & $-0.45$ & $54.26$ & $-5.40$ & $33.95$ & $-3.33$ & $30.93$ & $-3.33$ & $34.44$ & $+11.11$ & $38.08$ & $-0.28$ & $38.33$ \\
\midrule
\rowcolor{tabBase}
\cellcolor{white} & Correctness & $-0.08$ & $16.84$ & $-1.80$ & $18.42$ & $0.00$ & $1.14$ & $0.00$ & $0.43$ & $-0.51$ & $7.21$ & $-0.48$ & $8.81$ \\
\cellcolor{white} & Consistency & $-0.15$ & $14.17$ & $-2.00$ & $6.29$ & $0.00$ & $0.00$ & $0.00$ & $0.00$ & $0.00$ & $0.00$ & $-0.43$ & $4.09$ \\
\cellcolor{white} & Last-switch & $-0.38$ & $37.63$ & $-2.20$ & $7.99$ & $0.00$ & $0.00$ & $0.00$ & $0.00$ & $0.00$ & $2.09$ & $-0.52$ & $9.54$ \\
\rowcolor{tabAccent}
\cellcolor{white}\multirow{-4}{*}{\rotatebox[origin=c]{90}{\textcolor{tabInk}{\scriptsize\bfseries\shortstack[c]{Qwen3\\14B}}}} & \textcolor{tabInk}{\bfseries StopHarm} & $-0.68$ & $47.33$ & $-4.00$ & $29.35$ & $0.00$ & $6.25$ & $0.00$ & $4.94$ & $+1.01$ & $45.66$ & $-0.73$ & $26.71$ \\
\bottomrule
\end{tabular}
\vspace{-12pt}
\end{table*}

\begin{figure}[t]
\centering
\begin{minipage}[t]{0.47\textwidth}
\centering
\textbf{(a) Input features}\\[2pt]
\includegraphics[width=\linewidth,trim=518.4bp 0bp 0bp 42bp,clip]{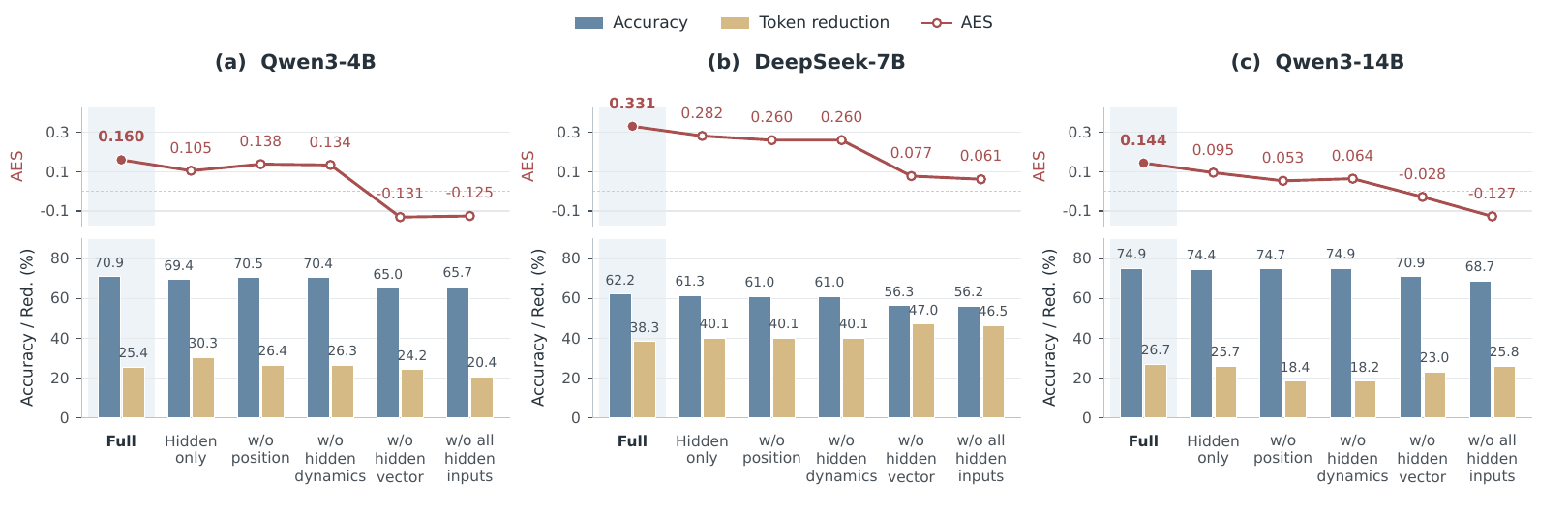}
\end{minipage}\hfill
\begin{minipage}[t]{0.51\textwidth}
\centering
\textbf{(b) Checkpoint schedule}\\[2pt]
\includegraphics[width=\linewidth,trim=561.6bp 0bp 0bp 23bp,clip]{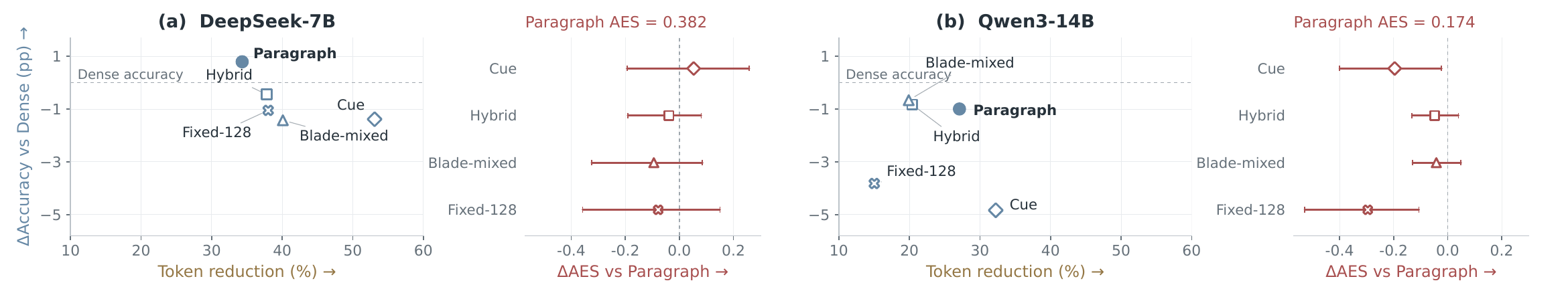}
\par\vspace{8pt}
\textbf{(c) Loss objective}\par\vspace{3pt}
{\scriptsize
\setlength{\tabcolsep}{2pt}
\renewcommand{\arraystretch}{1.08}
\begin{tabular}{@{}llrrr@{}}
\toprule
Model & Loss & $\Delta$Acc & Red. & AES \\
\midrule
Qwen3-4B & BCE+traj. & $-0.19$ & $21.79$ & $\mathbf{0.185}$ \\
           & BCE       & $-2.48$ & $27.98$ & $0.088$ \\
\addlinespace[2pt]
DeepSeek-7B & BCE+traj. & $+0.79$ & $34.32$ & $\mathbf{0.382}$ \\
             & BCE       & $-0.79$ & $31.90$ & $0.245$ \\
\bottomrule
\end{tabular}}
\end{minipage}
\caption{(a) Input-feature, (b) checkpoint-schedule, and (c) loss-objective ablations.}
\label{fig:ablation-qwen14}
\vspace{-12pt}
\end{figure}

With the harm target fixed, Figure~\ref{fig:ablation-qwen14} compares the
remaining choices by the accuracy--efficiency score (AES;
\citealp{luo-etal-2026-o1}; Appendix~\ref{app:exp-protocol}). For the
\textbf{training objective}, adding the request-level trajectory term to BCE
raises AES from 0.088 to 0.185 on Qwen3-4B and from 0.245 to 0.382 on
DeepSeek-7B at the main seeds. On Qwen3-14B, the \textbf{input features} show
that stop harm is read mainly from the hidden state: the hidden vector alone
retains AES 0.095 of the full input's 0.144, whereas removing it lowers
accuracy by 4.0--6.2 points and AES below zero, and the position and
hidden-dynamics scalars add savings at unchanged accuracy. On the same model,
paragraphs are a robust default \textbf{checkpoint schedule}: after retraining
and recalibration, no alternative among LYNX reflection cues (Cue), BLADE
sentence-and-cue points (Blade-mixed), their union with paragraph and
fixed-budget points (Hybrid), and a 128-token grid (Fixed-128) improves AES
with a paired bootstrap 95\% interval above zero, and the sparser Cue and
Fixed-128 fall 3.8--4.8 points below Full-CoT, against 1.0 for Paragraph.
Appendix~\ref{app:ablation-results} reports additional models. The target thus
accounts for StopHarm's advantage over proxy targets, and the objective and
features help realize it.

\subsection{Mechanism of harm supervision}
\label{sec:exp-mechanism}

\paragraph{Setup.}
To locate the source of the gains in Table~\ref{tab:controlled}, we compare the
frozen StopHarm probe with a Correctness probe trained
with the same recipe and seed on $U=1-Y^S$. By the correctness of its stopping
and reference answers, each checkpoint is in state CC, CW, WC, or WW. $U$ marks
WC and WW states as positive, whereas $H$ marks only WC states, where
stopping loses a correct reference answer: the two targets differ \emph{only}
on WW states. On 1{,}200 held-out MATH questions, we sweep each score's
threshold and average the largest token reduction with empirical lost-correct
rate at most $x$ over $x\in[0,5\%]$, in percentage points (pp) of Full-CoT
tokens. This frontier area splits into a harm-free channel (YF0) from
reference-failed runs ($Y^F=0$), where stopping cannot lose a correct reference
answer, and a reference-correct channel (YF1), where the two targets coincide.
Ranges span the three models; brackets are 95\% bootstrap intervals
(Appendix~\ref{app:mech-protocol}).

\begin{figure}[t]
\centering
\includegraphics[width=0.90\textwidth,trim=7.5bp 8bp 2.8bp 5.2bp,clip]{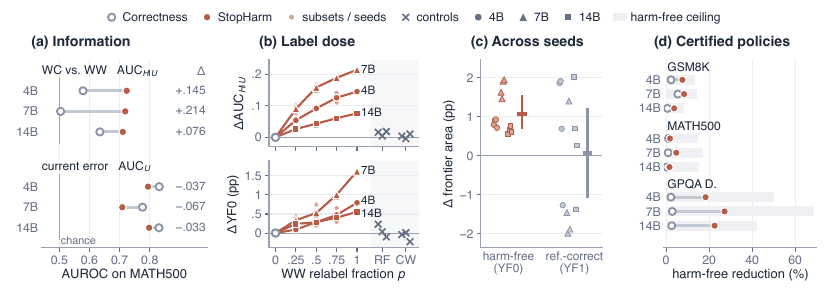}
\caption{Mechanism of harm supervision (4B, 7B, 14B: Qwen3-4B, DeepSeek-7B,
Qwen3-14B). \textbf{(a)} MATH500 AUROC for WC versus WW states (top) and
the current error (bottom). \textbf{(b)} Change from $p=0$ when the WW rows
of a fraction $p$ of reference-failed training questions are relabeled ($p=1$:
StopHarm); light points: subset draws; RF, CW: controls. \textbf{(c)} StopHarm
minus Correctness frontier area by channel for 12 model--seed pairs, with the
pooled mean and 95\% interval. \textbf{(d)} Token reduction on reference-failed
runs at certified operating points; gray tracks: harm-free ceiling.}
\label{fig:mechanism}
\vspace{-12pt}
\end{figure}

\paragraph{Harm supervision separates harmful from harmless errors.}
On MATH500, Correctness barely separates WC
from WW states ($\mathrm{AUC}_{H\mid U}$, the AUROC for $H$ given $U=1$, is
0.50--0.63). StopHarm raises this AUROC by 0.08--0.21, whereas Correctness
predicts the current error better by 0.03--0.07 (Figure~\ref{fig:mechanism}a).
Each probe thus learns what its target specifies. A fitted mapping of the three
proxy scores does not recover this
information: adding the StopHarm score lowers its held-out log loss for $H$ on
MATH500, GSM8K, and GPQA Diamond, evidence of the information
gap in Theorem~\ref{thm:gap}. The separation gain holds for four training seeds
(12 of 12 intervals above zero), under cross-fitting, and at every token
position (Appendix~\ref{app:mech-results}).

\paragraph{The separation comes from the WW labels.}
Starting from the Correctness labels, we relabel as $H=0$ the WW rows of a
random fraction $p$ of the reference-failed training questions and keep
everything else fixed; $p=1$ reproduces StopHarm exactly. Both
$\mathrm{AUC}_{H\mid U}$ and the harm-free frontier area rise with $p$
(Figure~\ref{fig:mechanism}b). Relabeling as many positive rows at random (RF)
or reweighting the positive class (CW) leaves both near their values at $p=0$,
and StopHarm exceeds RF in the harm-free channel by 0.52--1.72~pp, with all
intervals above zero. The WW labels, not the number or weight of positive
labels, thus supply both the separation and the harm-free savings.

\paragraph{The separation yields stable harm-free savings.}
At matched empirical risk, the harm-free channel of StopHarm exceeds that of
Correctness by 0.55--1.62~pp, so StopHarm saves 1.5--3.1 times as many tokens
on reference-failed runs. This
gain and its slope in $p$, our preregistered primary endpoints, hold
for every model after Holm correction. The gain is positive for all 12
model--seed pairs and pools to 1.07 [0.67, 1.55]~pp over seeds and 1.09
[0.85, 1.38]~pp under cross-fitting (Figure~\ref{fig:mechanism}c). The
reference-correct channel shows no systematic loss
(0.07 [$-1.08$, 1.21]~pp). In the preregistered cross-fitted confirmatory test,
the gain in total frontier area is 2.56
[1.72, 3.39]~pp. At operating points certified under the same risk budget,
StopHarm also saves more tokens on reference-failed runs for all nine
model--benchmark pairs, most on GPQA Diamond (18.4--27.2\% versus 2.2--2.9\% of
Full-CoT tokens; Figure~\ref{fig:mechanism}d). Appendix~\ref{app:mech-results}
traces these differences along the reasoning trajectory and reports the
harm-free gain under 111 perturbations, all with intervals above zero.

\begingroup
\subsection{Transfer and target-domain recertification}
\label{sec:exp-transfer}

Table~\ref{tab:main} certifies on MATH and transfers the frozen policy to the
other benchmarks. We test what a new task requires on ARC-Challenge, a
multiple-choice science benchmark that differs from MATH in both problem type
and domain, with $\alpha=0.03$ and $\delta=0.05$. We compare three settings:
\textbf{A} applies the MATH-trained probe with its MATH-certified threshold;
\textbf{B} keeps the same probe and candidate thresholds and recertifies the
threshold on 700 ARC requests; \textbf{C} trains the probe and certifies the
threshold on ARC. B and C satisfy the conditions of
Proposition~\ref{prop:cert} on ARC (Corollary~\ref{cor:recert}); A does not.

\begin{table}[t]
\caption{Transfer and recertification on ARC-Challenge ($\alpha=0.03$,
$\delta=0.05$). $\Delta$Acc is the accuracy change relative to Full-CoT
(points); LC and RC are lost-correct and recovered-correct rates over all test
questions (\%), so $\Delta\mathrm{Acc}=\mathrm{RC}-\mathrm{LC}$; TR is token
reduction (\%). A and B use the 1{,}172 official test questions; C moves 100
of them into its training set and uses the remaining 1{,}072, on which A gives
nearly identical values. For DeepSeek-7B,
276 of 1{,}172 Full-CoT outputs omit the required boxed option and are graded
incorrect; most of its RC comes from these questions, so we compare its TR.}
\label{tab:arc}
\centering
\small
\setlength{\tabcolsep}{4pt}
\begin{tabular}{@{}llllcrrrr@{}}
\toprule
Model & Setting & Probe & Threshold & Guarantee & $\Delta$Acc & LC & RC & TR \\
\midrule
\multirow{3}{*}{Qwen3-4B}
 & A: transfer  & MATH & MATH & No  & $-3.24$ & 4.52 & 1.28 & 75.00 \\
 & B: recertify & MATH & ARC  & Yes & $-2.39$ & 3.33 & 0.94 & 60.44 \\
 & C: retrain   & ARC  & ARC  & Yes & $-1.59$ & 2.43 & 0.84 & 51.91 \\
\midrule
\multirow{3}{*}{DeepSeek-7B}
 & A: transfer  & MATH & MATH & No  & $+7.85$  & 0.68 & 8.53  & 22.24 \\
 & B: recertify & MATH & ARC  & Yes & $+12.97$ & 2.39 & 15.36 & 46.29 \\
 & C: retrain   & ARC  & ARC  & Yes & $+15.02$ & 1.77 & 16.79 & 47.36 \\
\bottomrule
\end{tabular}
\end{table}

Recertifying one threshold restores the guarantee and keeps most of the
savings (Table~\ref{tab:arc}). On Qwen3-4B, the MATH threshold transfers with
LC 4.52\%; recertification lowers LC to 3.33\% at 60.44\% token reduction and
narrows the accuracy change from $-3.24$ to $-2.39$ points. On DeepSeek-7B,
recertification raises token reduction from 22.24\% to 46.29\%, on par with
retraining (47.36\%). Retraining lowers LC further but trains a new probe for
every task. Direct transfer (A) already saves 75.00\% and 22.24\% of tokens;
on ARC, the MATH-trained probe thus needs only a recertified threshold to add
the guarantee.
\par\endgroup

\section{Related Work}
\label{sec:related}

Training-based methods shorten reasoning by training the generator
\citep{aggarwal2025l,xia-etal-2025-tokenskip}; early stopping instead ends a
single trajectory of a frozen generator. Signal-based stoppers threshold the
confidence, consistency, or entropy of trial answers
\citep{yang2026dynamic,fu2025reasoning,wang2026entropythinkreasoningmodel},
and only some failed confidence- or consistency-based exits are stop harm, as
full reasoning also gets the rest wrong
\citep{min2026stopreasoningconvergessemanticpreserving}. Learned stoppers and
hidden-state probes predict current-answer correctness or sufficiency
\citep{zhang2025reasoning,akgül2025lynx,fu2026blade,dong2026learnstop}, arrival
at the final answer
\citep{wu2025thought,nagle2026terminatorlearningoptimalexit,liu-wang-2025-answer},
or eventual success \citep{afzal2025knowingsayingllmrepresentations}, i.e., the
proxy targets of Table~\ref{tab:targets}; optimal-stopping analysis shows
correctness thresholds can be suboptimal under an accuracy--length reward
\citep{ehab2026ospruner}. Distribution-free risk control
\citep{angelopoulos2022learntestcalibratingpredictive,angelopoulos2024conformal}
lets stoppers bound premature, wrong, or hopeless exits and probe errors
\citep{akgül2025lynx,xie2025statistical,wang2026conformal,wu2025thought} or
lost-correct risk \citep{dong2026learnstop}. All of them threshold given
signals or proxy-trained scores; Appendix~\ref{app:related} details these and
adjacent methods.

\section{Conclusion}
\label{sec:conclusion}

We introduced StopHarm, which directly supervises stop harm: the event that
stopping yields a wrong answer although full reasoning would answer correctly.
This label equals the request's lost-correct loss at the stopping checkpoint,
aligning training with certification. Theoretically, even Bayes-optimal proxy
scores can merge states that require opposite stopping actions, and direct
supervision improves local utility when the learned score orders their risks
accurately enough. Across three models and five benchmarks, StopHarm reduces
generated tokens by 25.4--38.3\% with average accuracy drops below one point.
In controlled comparisons, harm supervision better separates recoverable errors
from reference failures, unlocking harm-free savings that proxy targets forgo.

\section*{AI Use Statement}
\label{sec:ai-use}

In this work, we used generative AI tools to assist with code modification and
with language polishing and grammatical correction of author-written text.
We did not use generative AI tools to generate synthetic data, to develop
theoretical models or conceptual frameworks, to formulate mathematical claims or
supply critical ingredients of their proofs, to propose or refine hypotheses, to
design research methodology or experiments, to produce figures or experimental
results, or to interpret results; the remaining research subtasks for which
disclosure is required are not applicable to this work. All experimental design,
implementation decisions, analyses, results, and conclusions were produced and
verified by the authors. All AI-assisted code modifications were manually
reviewed and tested for correctness, and all language edits were reviewed to
ensure that they faithfully preserved the authors' intended meaning. We take
responsibility for the final content of this work, including any text or code
modified with the assistance of generative AI.

\section*{Reproducibility Statement}
\label{sec:reproducibility}

Section~\ref{sec:problem} and Appendix~\ref{app:firsthit} define the
protocols, stopping policies, and lost-correct risk.
Appendix~\ref{app:proofs} states the theoretical results with their assumptions
and proofs, Appendix~\ref{app:example} constructs the separation example, and
Appendix~\ref{app:cert} specifies the certification procedure and its guarantee.
Section~\ref{sec:exp-setup} and Appendix~\ref{app:exp-protocol} give the models,
data splits, generation and answering protocols, and metrics;
Appendices~\ref{app:exp-baselines}, \ref{app:exp-speed}, and
\ref{app:mech-protocol} give the baseline implementations, the timing protocol
and hardware, and the mechanism-analysis protocol. The supplementary material
provides the code, configurations, and scripts for checkpoint extraction,
feature computation, probe training, calibration, certification, and evaluation
that reproduce the results in Section~\ref{sec:experiments} and
Appendix~\ref{app:experiments}.

\bibliographystyle{iclr2027_conference}
\bibliography{references}

\appendix

\counterwithin{equation}{section}
\counterwithin{table}{section}
\counterwithin{proposition}{section}
\renewcommand{\theHequation}{\thesection.\arabic{equation}}
\renewcommand{\theHtable}{\thesection.\arabic{table}}
\renewcommand{\theHproposition}{\thesection.\arabic{proposition}}

\section{Full Statements and Proofs of the Theoretical Results}
\label{app:proofs}

Throughout this appendix, expectations are taken with respect to the
request-balanced checkpoint distribution $\nu$ of Section~\ref{sec:predictor}
unless marked otherwise, and all predictors share the features $Z$, the
stop-and-answer protocol, and the reference labels. Here $Z$ denotes the
available compressed features of the online history. Let $P$ cover the requests
and the generation randomness, let $K$ be the number of checkpoints of a
request, and let $p_+=\Pb_P(K>0)>0$. For a quantity $g_t$ defined on the
checkpoints of a request,
\begin{equation}
\E_\nu[g]=\frac1{p_+}\E_P\Bigl[\mathbf1\{K>0\}\frac1K\sum_{t=1}^Kg_t\Bigr].
\label{eq:request-balanced}
\end{equation}

\subsection{Supervision targets and conditional predictors}
\label{app:lemma}

\begin{lemma}[Bayes predictor of a supervision task]
\label{lem:bayes}
For any binary label $U$, let
\begin{equation}
\mathcal{L}_U(f)=\E\bigl[-U\log f(Z)-(1-U)\log(1-f(Z))\bigr].
\label{eq:lossU}
\end{equation}
Over all measurable probabilistic predictors, the optimal predictor is
$\eta_U(Z)=\Pb_\nu(U=1\mid Z)$, and
\begin{equation}
\mathcal{L}_U(f)-\mathcal{L}_U(\eta_U)
=
\E\,\KLdiv\bigl(\Bern(\eta_U(Z))\,\|\,\Bern(f(Z))\bigr).
\label{eq:excessU}
\end{equation}
\end{lemma}

This property follows from the strict propriety of the log loss: given $Z$, the
excess cross-entropy risk is exactly the KL divergence between two Bernoulli
distributions, which is nonnegative and vanishes only when $f=\eta_U$; taking the
expectation over $Z$ yields Eq.~\eqref{eq:excessU}. Related theory can be found
in \citet{agarwal2014surrogate} and \citet{pmlr-v195-bao23a}. By
Eq.~\eqref{eq:request-balanced}, $\mathcal L_U$ is the population form of the
pointwise term of Eq.~\eqref{eq:loss} with label $U$; taking $U=H$ defines
$\mathcal L_{\mathrm{pt},\nu}:=\mathcal L_H$, with Bayes predictor $\eta$.

The joint event also admits the factorization
\begin{equation}
\eta(Z)=\Pb(Y^S=0\mid Z)\,\Pb(Y^F=1\mid Y^S=0,Z).
\label{eq:factor}
\end{equation}
Accurately estimating the two conditional factors in Eq.~\eqref{eq:factor} also
recovers the stop-harm probability. The second factor describes the probability
of reference success given that stopping now is wrong, and thus retains the
conditional dependence between the two outcomes.

\subsection{Full statement and proof of \texorpdfstring{Theorem~\ref{thm:gap}}{Theorem 1}}
\label{app:thm1}

Let $m_Q(Q)=\E[\eta(Z)\mid Q]=\Pb(H=1\mid Q)$. In addition to
Eq.~\eqref{eq:gap}, the same information gap appears in the Brier loss on the
observed label $H$:
\begin{equation}
\inf_\psi\E\bigl[(H-\psi(Q))^2\bigr]-\E\bigl[(H-\eta(Z))^2\bigr]=\DQ.
\label{eq:brier}
\end{equation}
For the log loss,
\begin{equation}
\inf_\psi\mathcal L_{\mathrm{pt},\nu}(\psi\circ Q)-\mathcal L_{\mathrm{pt},\nu}(\eta)
=\E\,\KLdiv\bigl(\Bern(\eta)\,\|\,\Bern(m_Q(Q))\bigr)
=I(H;Z\mid Q).
\label{eq:logloss}
\end{equation}

\begin{proof}
Conditional expectation yields the orthogonal decomposition
\begin{equation}
\E\bigl[(\eta-\psi(Q))^2\bigr]
=
\E\bigl[(\eta-m_Q(Q))^2\bigr]
+
\E\bigl[(m_Q(Q)-\psi(Q))^2\bigr].
\label{eq:orth}
\end{equation}
The minimum is attained at $\psi=m_Q$, and the first term is $\DQ$; moreover,
$\DQ=0$ if and only if $\eta=m_Q$ almost surely, that is, if and only if $\eta$
is measurable with respect to $Q$. Decomposing the Brier loss on the label in the
same way, the common conditional Bernoulli noise $\eta(1-\eta)$ cancels, which
gives Eq.~\eqref{eq:brier}. Under the log loss, the best score post-processing is
again $m_Q$, and Lemma~\ref{lem:bayes} yields the KL form. The two optimal log
losses are the conditional entropies of $H$ given $Q$ and given $Z$,
respectively; since $Q$ is a function of $Z$, their difference is
$I(H;Z\mid Q)$.
\end{proof}

When $\DQ=0$, a score post-processing that allows non-monotone maps suffices to
recover the risk. When hidden states, positions, histories, or other scores are
added to the input of the post-processor, the corresponding information gap is
defined with the augmented $Q$.

\subsection{Full statement and proof of \texorpdfstring{Theorem~\ref{thm:value}}{Theorem 2}}
\label{app:thm2}

Here $b(Z)>0$ is the conditional expected computation saved by stopping relative
to completing the reference process $F$, with $\E[b]<\infty$. Both controllers
share this local benefit. Because the cost
itself can also distinguish states, the proxy controller observes $b$ as well.
The utility $J_\lambda$ in Eq.~\eqref{eq:utility} is obtained from the Lagrangian
of the risk-constrained problem $\max_s\E[bs]$ subject to $\E[\eta s]\le\alpha$
by dropping the policy-independent constant.

Let $m_V(V)=\E[\eta\mid V]$. When each controller may use any measurable
randomized stopping rule of its available information, the optimal utilities of
the full-feature controller and of the proxy controller are, respectively,
\begin{equation}
J_Z^*=\E\bigl[(b-\lambda\eta)_+\bigr],
\qquad
J_V^*=\E\bigl[(b-\lambda m_V(V))_+\bigr],
\label{eq:optutil}
\end{equation}
where $(x)_+=\max\{x,0\}$.

\begin{proof}
The objective is linear in $s$, so pointwise maximization gives the optimal
full-feature rule $s^*(Z)=\mathbf{1}\{b>\lambda\eta(Z)\}$. For rules that depend
only on $V$, both $b$ and $s$ are $V$-measurable; replacing $\eta$ by its
conditional mean $m_V$ and maximizing pointwise in the same way yields $J_V^*$.
Since $b$ is known given $V$, the conditional Jensen inequality applied to the
positive-part function gives
$\E[(b-\lambda\eta)_+\mid V]\ge(b-\lambda m_V)_+$, and taking expectations yields
$\GQ(\lambda)\ge0$. Strictness comes from the different slopes of the
positive-part function on the two sides of zero. If, given $V$, the quantity
$b-\lambda\eta$ takes both positive and negative values with positive
probability, the conditional Jensen inequality is strict; if its values lie
almost surely on one side, equality holds. Hence the two-sided condition holds on
a set of values of $V$ with positive probability if and only if
$\GQ(\lambda)>0$.
\end{proof}

In Theorems~\ref{thm:value} and~\ref{thm:learned}, $b$ denotes the expected
computation saved relative to completing $F$. StopHarm's test
$q_t\le\theta$ corresponds to a constant benefit with $\theta$ in the role of
$b/\lambda$, and Corollary~\ref{cor:order} extends this correspondence to any
monotone post-processing of the score; at equality, either action may be chosen
by a prespecified rule.

\subsection{Proof of \texorpdfstring{Theorem~\ref{thm:learned}}{Theorem 3} and order invariance}
\label{app:thm3}

By Lemma~\ref{lem:bayes} with $U=H$, the pointwise excess risk is
\begin{equation}
\mathcal E_{\mathrm{pt},\nu}(f)
=\E\,\KLdiv\bigl(\Bern(\eta)\,\|\,\Bern(f)\bigr).
\label{eq:EH}
\end{equation}
Theorem~\ref{thm:learned} follows from the local regret bound
\begin{equation}
J_Z^*-J_\lambda(s_f)
\le
\lambda\E|f-\eta|
\le
\lambda\sqrt{\mathcal E_{\mathrm{pt},\nu}(f)/2}.
\label{eq:regret}
\end{equation}

\begin{proof}
Regret arises only where $f$ and $\eta$ fall on different sides of the boundary
$b/\lambda$, and its magnitude there is $|b-\lambda\eta|$. Since the boundary then
lies between $f$ and $\eta$, we have $|b-\lambda\eta|\le\lambda|f-\eta|$. Taking
expectations and applying the Bernoulli Pinsker inequality and the
Cauchy--Schwarz inequality yields Eq.~\eqref{eq:regret}. Eq.~\eqref{eq:lowerbound}
then follows from $J_\lambda(s_f)-J_V^*=\GQ(\lambda)-(J_Z^*-J_\lambda(s_f))$.
\end{proof}

The bound holds for every read-out $f$, including one trained with the complete
objective of Eq.~\eqref{eq:loss}: $\mathcal E_{\mathrm{pt},\nu}(f)$ is a
population quantity relative to $\eta$, whereas the training loss measures
empirical fit. For constant benefit, the best-threshold bound below is invariant
to strictly increasing score transformations; the raw pointwise excess risk need
not be.

\begin{corollary}[Order invariance]
\label{cor:order}
For any nondecreasing $\psi:(0,1)\to[0,1]$, the rule
$s_{\psi\circ f}(Z)=\mathbf1\{\psi(f(Z))<b(Z)/\lambda\}$ satisfies
\begin{equation}
J_\lambda(s_{\psi\circ f})-J_V^*
\ge\GQ(\lambda)-\lambda\sqrt{\mathcal E_{\mathrm{pt},\nu}(\psi\circ f)/2}.
\label{eq:order}
\end{equation}
If $b$ is constant, every $s_{\psi\circ f}$ is a threshold rule on $f$, so the
supremum of $J_\lambda$ over threshold rules on $f$ exceeds $J_V^*$ by at least
$\GQ(\lambda)-\lambda\sqrt{\mathcal E^{\uparrow}_{\nu}(f)/2}$, where
$\mathcal E^{\uparrow}_{\nu}(f)=\inf_\psi\mathcal E_{\mathrm{pt},\nu}(\psi\circ f)$.
The threshold class includes open and closed sublevel sets and the constant
rules. Restricting to closed sublevel sets gives the same supremum, since an
open cutoff is approached from below and $\E[b]<\infty$.
The quantity $\mathcal E^{\uparrow}_{\nu}(f)$ is invariant under strictly
increasing transformations of $f$ and vanishes when $\eta$ is a nondecreasing
function of $f$.
\end{corollary}

\begin{proof}
Theorem~\ref{thm:learned} and Eq.~\eqref{eq:regret} use only that the score
takes values in $[0,1]$; applying them to $\psi\circ f$ gives
Eq.~\eqref{eq:order}. For constant $b$, the set $\{u:\psi(u)<b/\lambda\}$ is an
initial segment of $(0,1)$, so $s_{\psi\circ f}$ stops exactly when $f$ lies
below a threshold. If $h$ is strictly increasing, the nondecreasing
post-processings of $h\circ f$ and of $f$ generate the same set of scores, which
gives the invariance. If $\eta=\psi_0\circ f$ for a nondecreasing $\psi_0$, then
$\mathcal E_{\mathrm{pt},\nu}(\psi_0\circ f)=0$.
\end{proof}

\subsection{Corresponding result under a fixed risk budget}
\label{app:budget}

For the risk-constrained problem $\max_s\E[bs]$ subject to
$\E[\eta s]\le\alpha$, the class of full-feature policies contains every policy
that depends only on $V$, so under the same true risk budget the optimal savings
of the former weakly dominate those of the latter. For a learned predictor with a
known bound $\E|f-\eta|\le e$, the predicted-risk constraint can be tightened to
$\alpha-e$. Since every stopping rule $s$ satisfies
$|\E[fs]-\E[\eta s]|\le e$, provided that $\alpha\ge2e$ and the corresponding
population optimization is solved, the selected rule has true risk at most
$\alpha$, and its savings are at least the full-feature optimum under budget
$\alpha-2e$. If this value exceeds the optimal savings of rules depending only on
$V$ under budget $\alpha$, the learned rule strictly dominates under the same
true risk budget. By Eq.~\eqref{eq:regret}, one may take
$e=\sqrt{\mathcal E_{\mathrm{pt},\nu}(f)/2}$. This comparison presupposes a known
bound on the population error and the solution of the population constrained
problem. The finite-candidate certification of Section~\ref{sec:cert} instead
directly tests the request-level losses of each complete candidate policy.

\section{Example 1: Identical Proxy Scores with Different Stop Harm}
\label{app:example}

\begin{example}
\label{ex:groups}
Consider two compressed feature groups $A$ and $B$, each with probability $1/2$.
Every trajectory has a single available checkpoint, followed by the end of the
reference. Table~\ref{tab:example-marginals} lists the conditional probabilities
in the two groups.
\end{example}

\begin{table}[h]
\caption{A mathematical construction in which the Bayes-optimal predictions of
the proxy tasks coincide while stop harm differs. Each group contains several
distinct prefixes; the stop-and-answer outcome can be a deterministic function of
the full prefix.}
\label{tab:example-marginals}
\centering
\small
\begin{tabular}{@{}lccccc@{}}
\toprule
Feature group & Stopping wrong & Disagreement & Later switch & Reference correct & Stop harm\\
\midrule
$A$ & $0.50$ & $0.40$ & $0.40$ & $0.50$ & $0.10$\\
$B$ & $0.50$ & $0.40$ & $0.40$ & $0.50$ & $0.20$\\
\bottomrule
\end{tabular}
\end{table}

The vector of Bayes-optimal predictions of the four proxy targets is identical in
the two groups, so the best stop-risk post-processing can only output $0.15$. The
Bayes-optimal stop-harm prediction, in contrast, separates $\eta(A)=0.10$ from
$\eta(B)=0.20$; hence
\begin{equation}
\DQ
=\tfrac12(0.10-0.15)^2+\tfrac12(0.20-0.15)^2
=\frac{1}{400}>0.
\label{eq:DQ-example}
\end{equation}

\paragraph{Joint distribution.}
Let the ground-truth answer be $7$. Within each group, the stopping answer and the
reference output are distributed as in Table~\ref{tab:example-joint}.

\begin{table}[h]
\caption{Within-group joint distribution of Example~\ref{ex:groups}.}
\label{tab:example-joint}
\centering
\small
\begin{tabular}{@{}lccc@{}}
\toprule
Group & Stopping answer $a^S$ & Reference output $a^F$ & Within-group probability\\
\midrule
$A$ & $7$ & $7$ & $0.4$\\
$A$ & $7$ & $5$ & $0.1$\\
$A$ & $5$ & $7$ & $0.1$\\
$A$ & $5$ & $5$ & $0.2$\\
$A$ & $5$ & $9$ & $0.2$\\
\midrule
$B$ & $7$ & $7$ & $0.3$\\
$B$ & $7$ & $5$ & $0.2$\\
$B$ & $5$ & $7$ & $0.2$\\
$B$ & $5$ & $5$ & $0.3$\\
\bottomrule
\end{tabular}
\end{table}

Each row of the table can correspond to a distinct type of full prefix, and these
types are compressed by $\Phi$ into the same group label. Both the stopping
answer and the reference answer can be set as deterministic functions of the
full-prefix type; the conditional probabilities in the table arise from mixing
different prefixes within a group.

In $A$, the probability that stopping is wrong is $0.1+0.2+0.2=0.5$, the
probability of answer disagreement is $0.1+0.1+0.2=0.4$, the probability of
reference success is $0.4+0.1=0.5$, and the stop-harm probability is $0.1$. In
$B$, the corresponding probabilities are $0.2+0.3=0.5$, $0.2+0.2=0.4$,
$0.3+0.2=0.5$, and $0.2$. Since only the reference output follows the
checkpoint, the event of a later switch coincides with the current output
differing from the reference output. The vector of the four proxy posteriors is
therefore the same in both groups:
\begin{equation}
Q(A)=Q(B)=\left(\tfrac12,\tfrac25,\tfrac25,\tfrac12\right),
\qquad
\eta(A)=\tfrac1{10},\quad\eta(B)=\tfrac15.
\label{eq:Q-example}
\end{equation}
All entries of Table~\ref{tab:example-marginals} thus follow from the single
joint distribution in Table~\ref{tab:example-joint}.

\paragraph{Decision value and fixed risk budget.}
Let $b(A)=b(B)=1$ and $\lambda=20/3$. Then $b(A)-\lambda\eta(A)=1/3$ and
$b(B)-\lambda\eta(B)=-1/3$. The full-feature rule stops in $A$ and continues in
$B$, so $J_Z^*=\tfrac12\times\tfrac13=\tfrac16$. Since $Q$ and $b$ coincide in
the two groups, $m_V=3/20$ and $b-\lambda m_V=0$; hence $J_V^*=0$, and the
decision value is $\GQ(20/3)=1/6$. Under the risk budget $\alpha=1/20$, let
$s_A$ and $s_B$ be the stopping probabilities in the two groups; the risk is then
$\tfrac1{20}s_A+\tfrac1{10}s_B$, and the savings are $\tfrac12(s_A+s_B)$.
Stopping only in $A$ attains a risk of exactly $1/20$ with savings $1/2$. A rule
that reads only $V$ must set $s_A=s_B=\bar s$, with risk $\tfrac3{20}\bar s$;
feasibility requires $\bar s\le1/3$, so the maximum savings are $1/3$.

\paragraph{The construction under the training objective.}
Each request has one checkpoint, so $m_i$ in Eq.~\eqref{eq:softmin} equals the
logit of that checkpoint, and the trajectory term reduces to $-\log f(Z)$ on the
positive requests of a minibatch. For a binary target $U$ with prevalence
$p_U\in(0,1)$ and minibatches of $|\mathcal M|$ independent requests, the set
$\mathcal M_+$ is nonempty with probability $\gamma_U=1-(1-p_U)^{|\mathcal M|}$,
and the expected trajectory term is $-\gamma_U\E[\log f(Z)\mid U=1]$. Over
measurable scores, the expected objective of Eq.~\eqref{eq:loss} is therefore a
weighted cross-entropy with Bayes predictor
\begin{equation}
f_U^*(Z)=g_{w_U}(\eta_U(Z)),\qquad
g_w(u)=\frac{wu}{1-u+wu},\qquad
w_U=1+\frac{\rho\,\gamma_U}{p_U}.
\label{eq:composite-example}
\end{equation}
The map $g_w$ is strictly increasing. The proxy posteriors coincide in the two
groups, and so do their optimal scores under Eq.~\eqref{eq:loss}; with
$|\mathcal M|=24$ and $\rho=1$, these are $(0.75,0.70,0.70,0.75)$ in both groups.
The optimal StopHarm scores are $0.456$ in $A$ and $0.653$ in $B$, a strictly
increasing function of $\eta$, so their excess risk after monotone
post-processing in Corollary~\ref{cor:order} is zero. Every threshold in
$(0.456,0.653)$ stops in $A$ and continues in $B$, attaining $J_Z^*=1/6$, whereas
every controller reading the optimal proxy scores attains $J_V^*=0$. The
information gap in Eq.~\eqref{eq:DQ-example} and the decision value
$\GQ(20/3)=1/6$ thus carry over to the training objective.

\paragraph{A special case with sufficient features.}
The construction relies on $Z$ compressing the full prefix. If the error of
stopping now is a deterministic function of $Z$, that is, $1-Y^S=e(Z)$ for some
$e(Z)\in\{0,1\}$, then $\eta(Z)=e(Z)\,\Pb(Y^F=1\mid Z)$, and the exact posteriors
of the current error and of reference success already determine stop harm
jointly. More generally, the two exact conditional factors in
Eq.~\eqref{eq:factor} also determine $\eta$. The information gap of proxy scores
therefore depends on their specific relationship to the given features and the
joint label.

\section{From Checkpoint Prediction to Policy Execution}
\label{app:firsthit}

\subsection{Protocols, stopping policies, and paired outcomes}
\label{app:policy-details}

Let a request and its ground-truth answer $(X,Y^*)$ follow a target distribution
$P$, which also covers the generation randomness. The reference process $F$
generates the complete reasoning and the reference output $a^F$ under the
prespecified decoding protocol and budget $B$; termination and answer extraction
upon budget exhaustion belong to the protocol, and $Y^F=G(a^F,Y^*)$ for the
grading rule $G$. Checkpoints are paragraph boundaries of the reference
trajectory, so their occurrence depends only on the content generated so far;
the trajectory has $K$ checkpoints, the $t$-th at reasoning-token position
$n_t$. At checkpoint $t$, the stop-and-answer protocol $S$ ends thinking,
switches to answer decoding with a fixed prompt, decoding parameters, and parsing
rule, and produces $a_t^S$ with $Y_t^S=G(a_t^S,Y^*)$. Offline labeling, policy
replay, and online execution use the same $S$.

Let $\mathcal F_t$ be the history available online at checkpoint $t$, including
the prefix and the current and past features and scores. A stopping policy
$\pi$ has stopping time $\tau\in\{1,\ldots,K\}\cup\{\star\}$, where $\star$
indicates that no early stop occurs; each $A_{\pi,t}=\mathbf1\{\tau=t\}$ is
$\mathcal F_t$-measurable, and $\sum_tA_{\pi,t}\le1$. A continue action advances
along $F$ to the next checkpoint. The policy output has correctness
$Y^\pi=Y_t^S$ if $\tau=t$ and $Y^\pi=Y^F$ otherwise. Offline, each stopping
branch copies the generation state of the reference prefix and uses randomness
independent of reference decoding, so the reference trajectory is unperturbed
and every stopping outcome is paired with the reference outcome of its own
trajectory.

\begin{proof}[Proof of Proposition~\ref{prop:exact}]
If the policy stops at $t$, then $Y^\pi=Y_t^S$, and only this position contributes
to the right-hand side of Eq.~\eqref{eq:exact}; if it never stops, then
$Y^\pi=Y^F$ and both sides vanish. Taking expectations yields the risk identity.
\end{proof}

\subsection{Full-history risk}
\label{app:history}

Let $\Mcp=\E_P[K]\in(0,\infty)$, let $p_t=\Pb(H_t=1\mid\mathcal{F}_t)$ be the
full-history conditional risk, and let $f_t$ be any $\mathcal{F}_t$-measurable
probability score. The existence indicator $\mathbf{1}\{K\ge t\}$ and the
current checkpoint are measurable with respect to the history up to that
position; later checkpoints in the analysis are potential checkpoints of the
same reference process, and an online policy always uses only the history
generated before it stops. The average KL error of $f$ relative to the
full-history conditional risk is
\begin{equation}
\Ehist(f)
=
\frac{1}{\Mcp}\E_P\sum_{t=1}^{K}
\KLdiv\bigl(\Bern(p_t)\,\|\,\Bern(f_t)\bigr).
\label{eq:Ehist}
\end{equation}

\begin{proposition}[Full-history prediction error and policy risk estimation]
\label{prop:histrisk}
For any causal stopping policy $\pi$,
\begin{equation}
\Bigl|\RLC(\pi)-\E_P\sum_tA_{\pi,t}f_t\Bigr|
\le
\sqrt{\Mcp\Ehist(f)/2}.
\label{eq:propC1}
\end{equation}
\end{proposition}

\begin{proof}
By Eq.~\eqref{eq:exact} and the $\mathcal{F}_t$-measurability of $A_{\pi,t}$, the
tower property of conditional expectation gives
$\RLC(\pi)=\E_P\sum_tA_{\pi,t}p_t$. Since each request has at most one selected
position, the Cauchy--Schwarz inequality gives
$\bigl|\E_P\sum_tA_{\pi,t}(p_t-f_t)\bigr|\le\bigl(\E_P\sum_t(p_t-f_t)^2\bigr)^{1/2}$;
applying the Bernoulli Pinsker inequality to each term and substituting
Eq.~\eqref{eq:Ehist} yields the claim.
\end{proof}

If $f_t=f(Z_t)$ reads compressed features, $\Ehist$ still takes the full-history
posterior $p_t$ as its reference, thereby accounting for both the history
information omitted by the compressed features and the prediction error of the
read-out. The actual stopping events of the deployed policy are measurable with
respect to the online history, so the bound applies to it as well.

\subsection{Stopping-time stability under a common decision boundary}
\label{app:stability}

Consider two scores on the same features, where $Z_t$ denotes the features used
by the current read-out and $\eta$ is the posterior of Section~\ref{sec:theory}.
The two policies run along the same reference trajectory, share the
stop-and-answer outcomes, a predictable boundary $c_t$, and checkpoint
eligibility, and apply the same fixed, deterministic, causal stopping logic to
the history of threshold decisions. Apart from these decisions, their inputs,
initial states, and update rules are identical; the stopping logic does not
separately read the differing numerical scores. Denote their stopping times by
$\tau_f$ and $\tau_\eta$, and define
\begin{equation}
d_t^f=\mathbf{1}\{f(Z_t)\le c_t\},
\qquad
d_t^\eta=\mathbf{1}\{\eta(Z_t)\le c_t\}.
\label{eq:stoptimes}
\end{equation}
These decisions are evaluated only at commonly eligible checkpoints; the
deployed test $q_t\le\theta$ uses the constant boundary $c_t=\theta$. For any
$\varepsilon>0$, define the expected number of eligible checkpoints near the
boundary as
\begin{equation}
\mathcal{B}_c(\varepsilon)
=
\E_P\sum_{t=1}^{K}
\mathbf{1}\{t\text{ is eligible for a threshold decision}\}\,
\mathbf{1}\{|\eta(Z_t)-c_t|\le\varepsilon\}.
\label{eq:Bnear}
\end{equation}

\begin{proposition}[Stopping-time stability under a common boundary]
\label{prop:stability}
For any $\varepsilon>0$,
\begin{equation}
\Pb_P(\tau_f\ne\tau_\eta)
\le
\min\Bigl\{1,\ \mathcal{B}_c(\varepsilon)+\frac{p_+}{2\varepsilon^2}
\E_\nu\bigl[K\,\KLdiv\bigl(\Bern(\eta)\,\|\,\Bern(f)\bigr)\bigr]\Bigr\}.
\label{eq:propC2}
\end{equation}
If $K\le K_{\max}$ almost surely, the second term is at most
$p_+K_{\max}\mathcal E_{\mathrm{pt},\nu}(f)/(2\varepsilon^2)$.
\end{proposition}

\begin{proof}
If the two policies have identical threshold-decision sequences, their shared
stopping logic produces identical stopping times. Hence differing stopping times
imply a differing threshold decision at some commonly eligible checkpoint. If
$|\eta(Z_t)-c_t|>\varepsilon$ at that checkpoint, different decisions require
$|f(Z_t)-\eta(Z_t)|>\varepsilon$. Applying the union bound and Markov's
inequality to these two kinds of checkpoints, then the identity
$\E_P\sum_tg_t=p_+\E_\nu[Kg]$ from Eq.~\eqref{eq:request-balanced} and the
Bernoulli Pinsker inequality, yields Eq.~\eqref{eq:propC2}.
\end{proof}

When $\tau_f=\tau_\eta$, the shared stop-and-answer and reference-fallback
protocols give the two policies the same output correctness, so
$|\RLC(\pi_f)-\RLC(\pi_\eta)|\le\Pb(\tau_f\ne\tau_\eta)$. If the normalized cost
satisfies $\bar C_\pi\in[0,1]$ and the two policies incur the same cost whenever
their stopping times coincide, the expected cost difference obeys the same bound;
if the two read-outs have different additional overheads, the overhead difference
must be accounted for separately. If there exist $\varepsilon_m\downarrow0$ such
that $\mathcal{B}_c(\varepsilon_m)\to0$ and
$\E_\nu[K\,\KLdiv(\Bern(\eta)\,\|\,\Bern(f_m))]/\varepsilon_m^2\to0$, then
Eq.~\eqref{eq:propC2} implies that the stopping times agree with probability
tending to one, and the differences in risk and in the above expected cost also
vanish. This result compares the learned rule and the ideal-score rule under a
common boundary and shared execution logic; policies with different thresholds
obtained by separate certification are evaluated through their respective
request-level losses.

\subsection{Effect of adaptive selection on risk estimation}
\label{app:adaptive}

Consider two equally likely request runs, both with a correct reference and each
with four checkpoints:
\begin{center}
\small
\setlength{\tabcolsep}{4pt}
\begin{tabular}{@{}lllll@{}}
\toprule
Request & Checkpoint 1 & Checkpoint 2 & Checkpoint 3 & Checkpoint 4\\
\midrule
Path $A$ & $A,\ H_1=1$ & $A,\ H_2=1$ & $\mathrm{shared},\ H_3=1$ & $\mathrm{shared},\ H_4=1$\\
Path $B$ & $B,\ H_1=0$ & $B,\ H_2=0$ & $\mathrm{shared},\ H_3=0$ & $\mathrm{shared},\ H_4=0$\\
\bottomrule
\end{tabular}
\end{center}
Each entry gives the feature $Z_t$ and harm label $H_t$. Both requests have four
checkpoints, so $\nu$ weights the eight checkpoints equally, and the exact
posteriors are $\eta(A)=1$, $\eta(B)=0$, and $\eta(\mathrm{shared})=1/2$. With
the constant boundary $0.6$ and stopping after two consecutive qualifying
checkpoints, path $B$ stops at the second checkpoint and path $A$ at the fourth.
The true policy risk is $1/2$, whereas the expected score at the selected
positions is
$\E\sum_tA_{\pi,t}\eta(Z_t)=\tfrac12\times0+\tfrac12\times\tfrac12=\tfrac14$.

Since the posteriors above are exact, the discrepancy arises entirely from
adaptive selection: only path $A$ reaches the third checkpoint without having
stopped, and this history information is not contained in the current compressed
features. The full-history conditional risk captures this selection information;
Proposition~\ref{prop:histrisk} therefore uses it as the error reference, and
request-level certification measures the loss directly at the actual stopping
position.


\section{Main Notation}
\label{app:notation}

\begin{center}
\small
\begin{tabular}{@{}p{0.2\linewidth}p{0.74\linewidth}@{}}
\toprule
Symbol & Definition\\
\midrule
$F,S,G$ & Fixed reference process, stop-and-answer protocol, and grading rule\\
$B,n_t,\ell_t^S$ & Generation budget, reasoning tokens at checkpoint $t$, and generated answer tokens of $S$ at $t$\\
$C(\pi)$ & Generated-token cost of a policy at the point where it answers\\
$K,p_+,\Mcp$ & Number of checkpoints of a request, $\Pb_P(K>0)$, and $\E_P[K]$\\
$Y^F,Y_t^S,Y^\pi$ & Correctness of the reference, of stopping now, and of the policy output\\
$H_t,\mathcal T_i^+$ & Joint event that stopping now is wrong and the reference is correct, and the harmful checkpoints of trajectory $i$\\
$\mathcal{F}_t,Z_t$ & Full online history, and the compressed features actually read out\\
$\tau,A_{\pi,t}$ & Stopping time, and indicator of the actual stopping position\\
$a_t,q_t$ & Probe logit and stop-harm score $q_t=f_\phi(Z_t)=\sigma(a_t)$\\
$\rho,\beta,m_i$ & Weight of the trajectory term, soft-min temperature, and normalized soft-min of the harmful logits of trajectory $i$\\
$\theta$ & Certified score threshold\\
$\nu,\eta(Z)$ & Request-balanced checkpoint distribution, and the stop-harm probability under it, which is the Bayes predictor of the pointwise term\\
$Q,\psi$ & Fixed score of a proxy predictor, and a post-processing map\\
$\DQ$ & Stop-harm information that post-processing reading only $Q$ cannot recover (Theorem~\ref{thm:gap})\\
$b,\lambda$ & Expected computation saved relative to completing $F$, and price of risk\\
$s,s^*,s_f$ & Stopping rule, optimal rule under full risk information, and learned-score rule\\
$J_\lambda,V=(Q,b)$ & Local risk--compute utility, and the score and cost information available to the proxy controller\\
$\GQ(\lambda)$ & Decision value of risk information, i.e., the optimal utility gain of full risk information over proxy information (Theorem~\ref{thm:value})\\
$\mathcal E_{\mathrm{pt},\nu},\mathcal E^{\uparrow}_{\nu}$ & Pointwise excess cross-entropy of a read-out relative to $\eta$, and its value after the best monotone post-processing (Corollary~\ref{cor:order})\\
$\Ehist$ & KL error of a score relative to the full-history posterior (Proposition~\ref{prop:histrisk})\\
$c_t,\mathcal B_c(\varepsilon)$ & Common decision boundary, and expected number of eligible checkpoints within $\varepsilon$ of it\\
$L_j,\bar L_j$ & Request loss of the $j$-th candidate, and its cumulative envelope\\
$\alpha,\delta$ & Request-level risk budget, and upper bound on the certification failure probability\\
$\RLC,\RRC$ & Probability of losing a correct reference answer, and probability of recovering an answer the reference gets wrong\\
\bottomrule
\end{tabular}
\end{center}

\section{Candidate Selection and Request-Level Risk Certification}
\label{app:cert}

\subsection{Request-level loss and fixed-sequence testing}
\label{app:order}

Continue actions advance along the reference process $F$, and offline stopping
branches leave the reference trajectory unperturbed. Given the recorded
reference trajectories, checkpoint features, and paired stopping outcomes, the
stopping checkpoint, request loss, and generation cost of every frozen candidate
follow by replay, so all candidates reuse the same paired records. Before the
calibration data are used, the probe, feature transformations, confirmation
rule, candidate thresholds $\theta_1<\cdots<\theta_J$ taken from the scores of
training requests, risk parameters, and selection rule are fixed. By
Proposition~\ref{prop:exact}, the loss of request $X$ under the $j$-th candidate
$\pi_j$ is $L_j(X)=\sum_tA_{\pi_j,t}H_t$, and the tested quantity is its
cumulative envelope
\begin{equation}
\bar L_j(X)=\max_{\ell\le j}L_\ell(X).
\label{eq:envelope}
\end{equation}
Each candidate stops only at a checkpoint with $q_t\le\theta_\ell$, so
$\bar L_j(X)\le\mathbf1\{\min_{t\in\mathcal T^+}q_t\le\theta_j\}$, where
$\mathcal T^+$ collects the harmful checkpoints of $X$ and the minimum over an
empty set is $+\infty$. The certified quantity is thus controlled by the lowest
harmful score of each request, which the trajectory term of Eq.~\eqref{eq:loss}
raises.

For a prespecified risk budget $\alpha\in(0,1)$ and significance level
$\delta\in(0,1)$, we compute on the $\ncert$ independent calibration requests
\begin{equation}
V_j=\sum_{i=1}^{\ncert}\bar L_j(X_i),
\qquad
p_j=\sum_{v=0}^{V_j}\binom{\ncert}{v}\alpha^v(1-\alpha)^{\ncert-v}.
\label{eq:pvalue}
\end{equation}
Here $p_j$ is the exact binomial lower-tail $p$-value for the null hypothesis
$\E[\bar L_j]>\alpha$. Following fixed-sequence Learn-then-Test
\citep{angelopoulos2022learntestcalibratingpredictive}, we reject this null
hypothesis and proceed if $p_j\le\delta$, and we terminate the testing sequence
at the first $p_j>\delta$. Among the passing candidates and the reference policy,
whose lost-correct risk is zero, the procedure returns the policy with the
largest generation-token reduction on the calibration requests, breaking ties by
larger stopping coverage and then by earlier position in the order.
Algorithm~\ref{alg:cert} summarizes the procedure.

\begin{algorithm}[h]
\caption{Certification of frozen candidate policies}
\label{alg:cert}
\begin{algorithmic}[1]
\Require frozen probe and confirmation rule; thresholds
$\theta_1<\cdots<\theta_J$ fixed on training requests; independent calibration
requests; risk parameters $\alpha,\delta$
\State $\widehat\Theta_{\mathrm{cert}}\gets\emptyset$
\For{$j=1,\ldots,J$}
  \State Replay $\pi_j$ on every calibration request and compute $\bar L_j$ by
  Eq.~\eqref{eq:envelope}
  \State Compute $V_j$ and the exact binomial lower-tail $p$-value $p_j$ by
  Eq.~\eqref{eq:pvalue}
  \If{$p_j\le\delta$}
    \State $\widehat\Theta_{\mathrm{cert}}\gets\widehat\Theta_{\mathrm{cert}}\cup\{\theta_j\}$
  \Else
    \State \textbf{break} \Comment{end the sequence; later candidates are not tested}
  \EndIf
\EndFor
\State \Return the policy in $\widehat\Theta_{\mathrm{cert}}$ or the reference
policy with the largest calibration generation-token reduction
\end{algorithmic}
\end{algorithm}

\subsection{Risk guarantee for the complete policy}
\label{app:prop2}

\begin{proposition}[Risk guarantee for the complete policy]
\label{prop:cert}
Conditional on the training and development data, suppose that the predictor,
candidate policies, testing order, risk parameters, and selection rule are fixed,
and that the calibration requests, together with their generation randomness,
are i.i.d.\ samples from the deployment distribution under consistent generation
and answering protocols. The policy $\widehat\pi$ returned by the procedure in
Appendix~\ref{app:order} then satisfies
\begin{equation}
\Pb_{\mathrm{cal}}\bigl(\RLC(\widehat\pi)\le\alpha\bigr)\ge1-\delta.
\label{eq:guarantee}
\end{equation}
\end{proposition}

\begin{proof}
Write $\bar R_j=\E[\bar L_j]$. For a fixed candidate,
$V_j\sim\operatorname{Binomial}(\ncert,\bar R_j)$, and the stochastic
monotonicity of the binomial distribution in its parameter makes the $p$-value in
Eq.~\eqref{eq:pvalue} valid whenever $\bar R_j>\alpha$. Since $\bar L_j$ is
nondecreasing in $j$, so is $\bar R_j$. If some envelope is unsafe, let $j_0$ be
the first index with $\bar R_{j_0}>\alpha$; accepting any unsafe envelope
requires rejecting this first true null hypothesis, an event of probability at
most $\delta$. Hence, with probability at least $1-\delta$, all passing envelopes
are safe simultaneously. Because $L_j\le\bar L_j$, every passing policy then
satisfies $\RLC(\pi_j)\le\bar R_j\le\alpha$. Selecting among them by calibration
cost, or returning the reference policy, preserves the guarantee.
\end{proof}

Together with the accuracy identity of Section~\ref{sec:problem}, this bounds
the accuracy drop relative to the reference by $\alpha$ with probability at
least $1-\delta$. The procedure applies fixed-sequence Learn-then-Test to the
request-level envelope; its statistical unit is the request.

\subsection{Risk under varying thresholds}
\label{app:nonmonotone}

The request loss of a stopping policy can vary non-monotonically with the
threshold. Consider a reference-correct trajectory with three checkpoints whose
scores are $(h,l,l)$, where $0<l<h$; stopping at the second checkpoint is
harmless and stopping at the third is harmful. With stopping after two
consecutive qualifying checkpoints, increasing the threshold past $l$ and then
$h$ yields reference fallback, a stop at the third checkpoint, and a stop at the
second, respectively. The request loss is therefore $0$, then $1$, then $0$. The
envelope $\bar L_j$ is nondecreasing along the testing order by construction, so
the passing candidates form a prefix, and Proposition~\ref{prop:cert} applies to
this non-monotone loss.

\begingroup
\subsection{Risk under task shift and target-domain recertification}
\label{app:shift}

Proposition~\ref{prop:cert} controls the lost-correct risk under the
distribution that the calibration requests represent. We state what holds when
the policy is deployed on another task. A request run is $W=(X,\xi)$, where
$X$ is the request and $\xi$ collects the generation randomness of the
reference trajectory and the stopping branches. Under fixed generation and
answering protocols, the conditional law of $\xi$ given $X$ is shared across
tasks. Let $P_S$ and $P_T$ be the source (calibration) and target (deployment)
laws of $W$, with request marginals $P_S^X$ and $P_T^X$, and write
$\RLC^{S}(\pi)$ and $\RLC^{T}(\pi)$ for the lost-correct risk of a policy $\pi$
under each.

Every candidate policy decides when to stop from the probe scores through the
confirmation rule, and its request loss is $L_\pi=\sum_tA_{\pi,t}H_t$
(Appendix~\ref{app:order}). The loss therefore depends on a run only through
\[
\Gamma(W)=\bigl((q_t,H_t)\bigr)_{t\le K},
\]
the scores and stop-harm labels at the $K$ checkpoints of the run:
$L_\pi=g_\pi(\Gamma(W))$ for some $g_\pi$ with values in $\{0,1\}$. Let $Q_S$
and $Q_T$ be the laws of $\Gamma(W)$ under $P_S$ and $P_T$, and let
$\mathcal G^+$ be the set of values of $\Gamma$ with at least one harmful
checkpoint. Every run on which some policy loses a correct answer lies in
$\mathcal G^+$, and all such runs are reference-correct.

\begin{proposition}[Lost-correct risk under task shift]
\label{prop:shift}
(i) If $Q_T$ restricted to $\mathcal G^+$ is absolutely continuous with respect
to $Q_S$ restricted to $\mathcal G^+$, with $dQ_T/dQ_S\le B_\Gamma$
$Q_S$-almost everywhere on $\mathcal G^+$, then
$\RLC^{T}(\pi)\le B_\Gamma\,\RLC^{S}(\pi)$ for every candidate policy $\pi$;
otherwise set $B_\Gamma=+\infty$.
(ii) Every candidate policy satisfies
$\RLC^{T}(\pi)\le\RLC^{S}(\pi)+d_{\mathrm{TV}}(Q_S,Q_T)$.
Consequently, under the conditions of Proposition~\ref{prop:cert} for the
source distribution, the certified policy satisfies
\begin{equation}
\Pb_{\mathrm{cal}}\Bigl(\RLC^{T}(\widehat\pi)\le
\min\bigl\{B_\Gamma\alpha,\;\alpha+d_{\mathrm{TV}}(Q_S,Q_T)\bigr\}\Bigr)
\ge1-\delta.
\label{eq:shift}
\end{equation}
\end{proposition}

\begin{proof}
(i) Since $\RLC(\pi)=\E[L_\pi]$ and $g_\pi$ vanishes outside $\mathcal G^+$,
\[
\RLC^{T}(\pi)=\int_{\mathcal G^+}g_\pi\,dQ_T
=\int_{\mathcal G^+}g_\pi\,\frac{dQ_T}{dQ_S}\,dQ_S
\le B_\Gamma\int_{\mathcal G^+}g_\pi\,dQ_S=B_\Gamma\,\RLC^{S}(\pi).
\]
(ii) For every function $g$ with values in $[0,1]$,
$\bigl|\int g\,dQ_T-\int g\,dQ_S\bigr|\le d_{\mathrm{TV}}(Q_S,Q_T)$; apply it
to $g_\pi$. The policy $\widehat\pi$ depends only on the training,
development, and calibration data, so both inequalities hold for $\widehat\pi$
on every calibration draw, and Eq.~\eqref{eq:shift} follows on the event
$\{\RLC^{S}(\widehat\pi)\le\alpha\}$ of Proposition~\ref{prop:cert}.
\end{proof}

The bound measures shift in what the stopping rule observes, not in the
requests themselves. If $P_T\ll P_S$ on $\{\Gamma\in\mathcal G^+\}$ with
$dP_T/dP_S\le B$ there, then
$dQ_T/dQ_S=\E_{P_S}[dP_T/dP_S\mid\Gamma]\le B$ on $\mathcal G^+$, so
$B_\Gamma\le B$. Conversely, $B_\Gamma$ can be finite when $B$ is not, for
example when two tasks share no requests but induce similar score and harm
sequences. Runs without a harmful checkpoint, including every run that full
reasoning answers incorrectly, may shift arbitrarily. If, in addition, the
conditional law of the harm labels given the scores is shared across tasks,
$B_\Gamma$ is bounded by the density ratio of score sequences, which can be
estimated from unlabeled target requests.

\begin{proposition}[No transfer guarantee without target information]
\label{prop:nofree}
Fix a policy $\pi$ and let $\rho_\pi(x)=\E[L_\pi\mid X=x]$ be its per-request
lost-correct probability, which is shared across tasks. Every target task
satisfies $\RLC^{T}(\pi)=\E_{X\sim P_T^X}[\rho_\pi(X)]$, and
\[
\sup_{P_T^X}\RLC^{T}(\pi)=\sup_{x}\rho_\pi(x),
\]
where the supremum on the left ranges over all request distributions.
\end{proposition}

\begin{proof}
The identity follows from the tower property, since the conditional law of
$\xi$ given $X$ is shared. Because $\rho_\pi\le\sup_x\rho_\pi(x)$, no request
distribution exceeds the right-hand side, and a point mass at $x$ attains
$\rho_\pi(x)$.
\end{proof}

A guarantee valid for every target task would thus have to bound the loss
probability on every individual request, including requests never seen in
calibration, about which calibration data drawn from $P_S^X$ carry no
information. A guarantee on a new task therefore requires either an
assumption linking the tasks, as in Proposition~\ref{prop:shift}, or target
calibration data, as in the following corollary.

\begin{corollary}[Target-domain recertification]
\label{cor:recert}
Fix the probe, feature transformations, confirmation rule, candidate
thresholds, and testing order learned on the source training data. If $\ncert$
calibration requests, together with their generation randomness, are i.i.d.\
samples from the target deployment distribution under consistent protocols,
Algorithm~\ref{alg:cert} applied to them returns a policy $\widehat\pi_T$ with
$\Pb_{\mathrm{cal}}\bigl(\RLC^{T}(\widehat\pi_T)\le\alpha\bigr)\ge1-\delta$.
\end{corollary}

\begin{proof}
Proposition~\ref{prop:cert} conditions on the training and development data
and requires only that the predictor, candidates, testing order, risk
parameters, and selection rule be fixed before calibration and that the
calibration requests be i.i.d.\ from the deployment distribution. The
source-trained components are fixed independently of the target calibration
requests, so these conditions hold with the target as the deployment
distribution. Selecting among the passing candidates by cost on a separate
target selection set also preserves the guarantee, since with probability at
least $1-\delta$ every passing candidate is safe simultaneously.
\end{proof}

Recertification needs only the paired labels $H_t$ of the target calibration
requests, that is, one reference run and the stop-and-answer branches at its
checkpoints; no new probe is trained. Section~\ref{sec:exp-transfer}
evaluates it on ARC-Challenge.
\par\endgroup

\begingroup
\subsection{Online certification from audited deployment requests}
\label{app:online}

Algorithm~\ref{alg:cert} requires a held-out calibration set. Following the
betting approach of \citet{yu2026anytimesafepac}, the same frozen probe and
candidates $\pi_1,\ldots,\pi_J$ (Appendix~\ref{app:order}) can instead be
certified during deployment from randomly audited requests.

\paragraph{Feedback.}
Each request is audited with a prespecified probability, independently of the
request. An audited request runs and returns the full reference and records
the paired losses $L_j=Y^F(1-Y^{\pi_j})$ of all candidates, which by
Proposition~\ref{prop:exact} is StopHarm's training label at each candidate's
stopping checkpoint. Only audited requests cost extra: one reference run
shared by all candidates, the stopping branches, and grading.

\paragraph{Certification.}
Let $L_{j,m}$ be the loss of $\pi_j$ on the $m$-th audited request. Each
candidate keeps a wealth
\begin{equation}
K_{j,0}=1,\qquad
K_{j,m}=K_{j,m-1}\bigl(1+\lambda_{j,m}(\alpha-L_{j,m})\bigr),
\label{eq:wealth}
\end{equation}
with a bet $\lambda_{j,m}\in[0,1/(1-\alpha))$ that depends only on earlier
audits. Before each request, $\pi_j$ passes if every $\pi_\ell$ with $\ell\le j$
has current wealth at least $1/\delta$; the request is served by a passing
candidate chosen by a rule fixed on training data, or by the reference policy
if none passes.

\begin{proposition}[Anytime lost-correct guarantee]
\label{prop:online}
Suppose that the candidates, testing order, and betting and selection rules
are fixed before deployment; that the requests, with their generation
randomness, are i.i.d.\ under consistent protocols; that audits are
independent of the requests; and that the recorded losses are correct. Then
the policies $\pi_t$ serving requests $t=1,2,\ldots$ satisfy
\begin{equation}
\Pb\bigl(\forall t\ge1,\ \RLC(\pi_t)\le\alpha\bigr)\ge1-\delta.
\label{eq:online}
\end{equation}
\end{proposition}

\begin{proof}
The audited requests are i.i.d.\ from the deployment distribution. If
$R_j=\RLC(\pi_j)>\alpha$, each factor in Eq.~\eqref{eq:wealth} is positive
and has conditional mean $1+\lambda_{j,m}(\alpha-R_j)\le1$ given earlier
audits, so $K_{j,m}$ is a nonnegative supermartingale and Ville's inequality
gives $\Pb(\sup_mK_{j,m}\ge1/\delta)\le\delta$. Let $j_0$ be the first unsafe
candidate in the testing order. With probability at least $1-\delta$,
$\pi_{j_0}$ never passes, so neither does any later candidate, and every
served policy is a safe candidate or the reference policy, whose lost-correct
risk is zero. If no candidate is unsafe, the claim is immediate.
\end{proof}

\paragraph{Replay validation.}
We replay cached outputs of the three models on the five benchmarks
(1{,}000 resampled streams of 10{,}000 requests each; feedback only from
audited requests). Anytime validity matters: on MATH500, repeating the exact
binomial test of Eq.~\eqref{eq:pvalue} on the same audits selects an
over-budget policy in 8.0\%, 16.1\%, and 12.2\% of streams for Qwen3-4B,
DeepSeek-7B, and Qwen3-14B, versus 1.4\%, 1.3\%, and 1.8\% for online
certification. Across all 15 model--benchmark pairs, the online rate is
0.3--2.6\%, with every 95\% upper confidence limit below $\delta=5\%$. On
MATH500, online certification is also more accurate than the offline policy
for all three models and reduces tokens net of the audit cost
(Table~\ref{tab:online}).

\begin{table}[t]
\caption{Offline (Table~\ref{tab:main}) versus online certification. Each
cell is accuracy / token reduction (\%); online values are means over replay
streams, and their token reduction includes the audit cost.}
\label{tab:online}
\centering
\small
\setlength{\tabcolsep}{4pt}
\begin{tabular}{@{}llrrrrr@{}}
\toprule
Model & Certification & GSM8K & MATH500 & AIME 2024 & AIME 2025 & GPQA Diamond\\
\midrule
\multirow{2}{*}{Qwen3-4B}
 & Offline & 93.8/55.7 & 89.2/24.5 & 60.0/6.8 & 53.3/5.9 & 58.1/34.1\\
 & Online & 93.6/52.0 & 90.6/13.2 & 59.9/6.2 & 56.3/17.0 & 57.0/15.0\\
\midrule
\multirow{2}{*}{DeepSeek-7B}
 & Offline & 91.1/54.3 & 87.0/34.0 & 46.7/30.9 & 36.7/34.4 & 49.5/38.1\\
 & Online & 89.0/59.3 & 89.3/19.9 & 47.8/20.6 & 39.8/28.8 & 39.5/11.9\\
\midrule
\multirow{2}{*}{Qwen3-14B}
 & Offline & 95.5/47.3 & 87.8/29.3 & 66.7/6.3 & 60.0/4.9 & 64.6/45.7\\
 & Online & 95.0/52.8 & 90.8/13.6 & 66.6/9.4 & 59.9/16.7 & 63.5/6.7\\
\bottomrule
\end{tabular}
\end{table}
\par\endgroup

\section{Experimental Details}
\label{app:experiments}

\subsection{Data splits and evaluation protocol}
\label{app:exp-protocol}

\paragraph{Data splits.}
Training and calibration use only Hendrycks MATH, with question-level splits
stratified by its seven subjects: 200 training and 100 calibration questions
per subject. Model selection uses a subset of the training questions.

\paragraph{Generation and answering.}
Full-CoT samples with temperature $0.6$, top-$p$ $0.95$, top-$k$ $20$,
and a 13{,}000-token generation limit; reaching the limit invokes the
stop-and-answer protocol. At a stopping checkpoint, $S$ appends
\verb|\n</think>\n\n\boxed{| and greedily generates at most 48 answer tokens.

\begingroup
\paragraph{Grading.}
The grader $G$ compares the normalized last \verb|\boxed{}| answer with the
reference without a symbolic-equivalence check. GSM8K, AIME, and GPQA Diamond
have numeric or option answers, for which this check makes no difference; on
the free-form expressions of MATH500, an equivalent form such as \verb|3/2|
for \verb|\frac{3}{2}| is graded incorrect. Appendix~\ref{app:exp-grading}
reports MATH500 under an updated grader.
\par\endgroup

\paragraph{Accuracy--efficiency score (AES).}
Let $p$ and $L$ be answer accuracy and mean generated-token count, and let
$p_F$ and $L_F$ be the corresponding paired Full-CoT values. For figures
combining datasets, each quantity is first averaged equally across the
datasets. We then compute
\begin{equation}
\mathrm{AES}=1-\frac{L}{L_F}+
\begin{cases}
3(p-p_F)/p_F, & p\ge p_F,\\
5(p-p_F)/p_F, & p<p_F.
\end{cases}
\end{equation}
The accuracy term rewards gains and penalizes losses more strongly.

\subsection{Baseline implementations and operating points}
\label{app:exp-baselines}

\paragraph{Thought Calibration (TC).}
At reasoning-step boundaries, TC trains probes for current-answer
correctness (Correct) or agreement with the maximum-budget answer
(Consistent), and calibrates thresholds with Learn-then-Test.

\paragraph{LYNX.}
LYNX trains a forced-answer correctness probe at naturally occurring
reflection points. It applies class-conditional split conformal
calibration and stops when the prediction set first contains only the
positive class.

\paragraph{BLADE.}
BLADE labels a prefix sufficient when four sampled forced answers are all
correct, trains a compact probe on four adaptively selected hidden-state
layers, and calibrates its threshold by a quantile rule. It stops after
one threshold crossing at a self-doubt point or two consecutive crossings
at sentence ends.

\subsection{Supplementary results}
\label{app:exp-results}

\subsubsection{Additional ablation results}
\label{app:ablation-results}

\begin{figure}[t]
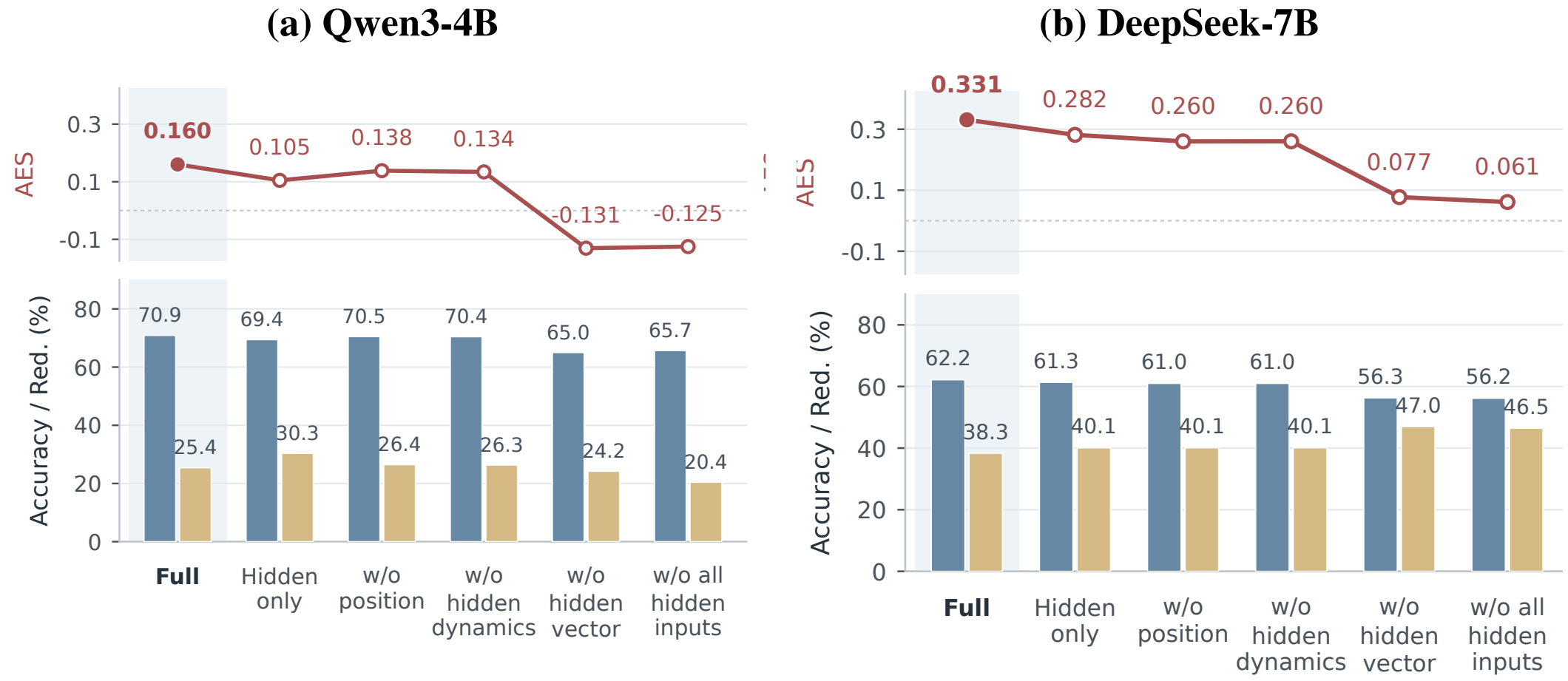

\centering
\begin{minipage}[t]{0.49\textwidth}
\centering
\textbf{(a) Qwen3-4B}\\[2pt]
\includegraphics[width=\linewidth,trim=0bp 0bp 518.4bp 42bp,clip]{figures/feature-ablation.pdf}
\end{minipage}\hfill
\begin{minipage}[t]{0.49\textwidth}
\centering
\textbf{(b) DeepSeek-7B}\\[2pt]
\includegraphics[width=\linewidth,trim=259.2bp 0bp 273.6bp 42bp,clip]{figures/feature-ablation.pdf}
\end{minipage}
\caption{Input-feature ablation for the other two models. Blue bars show
accuracy, gold bars show token reduction, and red lines show AES; shading
marks the full input. Hidden only retains the hidden vector. Removing the
hidden vector alone retains two hidden-derived scalars; removing all hidden
inputs also removes those scalars.}
\label{fig:feature-ablation-other}
\end{figure}

For the input-feature ablation, the full input attains the highest AES on both
Qwen3-4B and DeepSeek-7B (Figure~\ref{fig:feature-ablation-other}). The hidden
vector alone retains 66\% and 85\% of the full-input AES, respectively.
Removing the hidden vector lowers accuracy by 5.2--6.0 points and leaves AES
at most $-0.125$ on Qwen3-4B and 0.077 on DeepSeek-7B.

\begin{figure}[t]
\centering
\textbf{DeepSeek-7B}\\[2pt]
\includegraphics[width=0.76\textwidth,trim=0bp 0bp 561.6bp 23bp,clip]{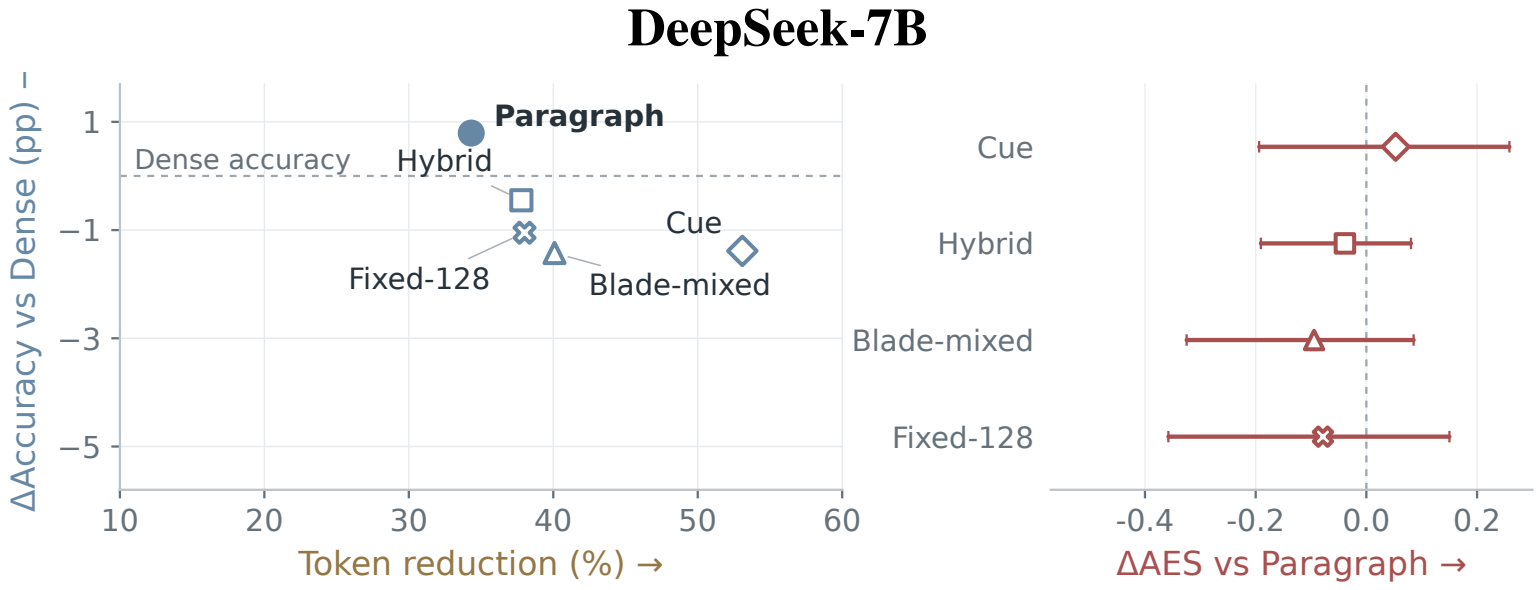}
\caption{Checkpoint-schedule ablation for DeepSeek-7B, averaged over
MATH500, AIME 2024, and GPQA Diamond. Left: accuracy change versus Full-CoT
against token reduction. Right: AES change versus Paragraph with paired
bootstrap 95\% intervals.}
\label{fig:checkpoint-ablation-deepseek}
\end{figure}

For the DeepSeek-7B checkpoint-schedule ablation
(Figure~\ref{fig:checkpoint-ablation-deepseek}), Paragraph is the only schedule
that exceeds Full-CoT accuracy. Cue gains 0.05 AES relative to Paragraph but
costs 2.2 accuracy points; no alternative has a paired bootstrap 95\% interval
for AES improvement entirely above zero.

\subsection{End-to-end latency measurement}
\label{app:exp-speed}

\paragraph{Protocol.}
We measure whether generated-token savings reduce execution time on a fixed,
cost-matched workload. The three models are timed on MATH500, GPQA Diamond, and
GSM8K using one NVIDIA L20 GPU per request, BF16, tensor parallelism of one,
vLLM eager mode, and single-request load. At each token, the model performs a
real forward pass and normal sampling computation before the frozen formal
token is replayed, and every request is answered at its formal endpoint. All
methods thus execute their evaluated trajectories, so latency differences
reflect execution cost rather than changes in the generated trajectory. Causal
features and probes run online, and the stop handoff and full-prefix
recomputation for the answer branch are included. Each question is paired with
its Full-CoT run on the same GPU and timed once. Hot-request timing runs from
prompt encoding through final-answer decoding; model loading and preparation of
the replay plan are excluded.

\paragraph{Weighting and metrics.}
For each dataset, positive question weights are fixed before timing and shared
by each policy and its paired Full-CoT run, so that the weighted token reduction
matches the policy's formal token reduction on the full test set. Speedup is the
ratio of weighted Full-CoT time to weighted policy time on the same questions,
not the mean of per-question speedups. Token reduction counts generated
reasoning and answer tokens; execution time also includes control and
answer-handoff overhead.

\paragraph{Comparison across methods.}
Table~\ref{tab:speed} averages each metric equally over the three datasets.
StopHarm attains the largest token reduction and the highest speedup on every
model: 1.71$\times$, 1.77$\times$, and 1.71$\times$ on Qwen3-4B, DeepSeek-7B,
and Qwen3-14B, compared with at most 1.60$\times$, 1.58$\times$, and
1.35$\times$ among the baselines. $\Delta$Acc.\ is computed on the timed
questions with the timing weights and describes the timed workload;
Table~\ref{tab:main} reports full-test accuracy.

\begin{table}[t]
\caption{End-to-end timing on cost-matched formal-token workloads. TR is
generated-token reduction (\%); $\Delta$Acc.\ is the weighted accuracy change
on the timed questions (percentage points); speedup is relative to paired
Full-CoT. Each entry averages dataset-level values equally over MATH500, GPQA
Diamond, and GSM8K; each request is timed once under single-request load.}
\label{tab:speed}
\centering
\definecolor{tabAccent}{HTML}{E6F3EF}
\small
\begin{tabular}{@{}llrrr@{}}
\toprule
Model & Method & TR (\%) & $\Delta$Acc. (pp) & Speedup \\
\midrule
\multirow{4}{*}{Qwen3-4B} & TC$_{\mathrm{Consistent}}$ & 16.54 & +0.46 & 1.21 \\
 & BLADE ($\delta=0.03$) & 31.51 & +0.00 & 1.60 \\
 & LYNX & 19.39 & -3.07 & 1.28 \\
\rowcolor{tabAccent}
 & \textbf{StopHarm} & 38.08 & +1.50 & 1.71 \\
\midrule
\multirow{4}{*}{DeepSeek-7B} & TC$_{\mathrm{Consistent}}$ & 16.90 & -3.89 & 1.21 \\
 & BLADE ($\delta=0.03$) & 31.66 & +1.67 & 1.58 \\
 & LYNX & 26.79 & -6.01 & 1.40 \\
\rowcolor{tabAccent}
 & \textbf{StopHarm} & 42.10 & +0.00 & 1.77 \\
\midrule
\multirow{4}{*}{Qwen3-14B} & TC$_{\mathrm{Consistent}}$ & 22.63 & -2.97 & 1.32 \\
 & BLADE ($\delta=0.03$) & 24.47 & +0.00 & 1.34 \\
 & LYNX & 23.57 & -0.69 & 1.35 \\
\rowcolor{tabAccent}
 & \textbf{StopHarm} & 40.78 & -0.52 & 1.71 \\
\bottomrule
\end{tabular}
\end{table}

\paragraph{Risk-budget sweep.}
For Figure~\ref{fig:speed-scan}, Full-CoT and the four policies share one set
of weights, fixed before timing to
match each policy's formal token reduction. Accuracy uses all 198, 500, and
1{,}319 test questions of GPQA Diamond, MATH500, and GSM8K.
Table~\ref{tab:alpha-sweep} lists the timed values. All twelve speedups exceed
one, and averaging the $\alpha=0.05$ entries over the three datasets recovers
the Qwen3-14B StopHarm entry of Table~\ref{tab:speed} (40.78\% and
1.71$\times$).

\begin{table}[t]
\caption{Timed values of the risk-budget sweep for Qwen3-14B
(Figure~\ref{fig:speed-scan}). TR is generated-token reduction (\%); E2E is
weighted end-to-end seconds per request; speedup is relative to Full-CoT on the
same weighted questions.}
\label{tab:alpha-sweep}
\centering
\small
\setlength{\tabcolsep}{4pt}
\begin{tabular}{@{}lrrrrrrrrr@{}}
\toprule
 & \multicolumn{3}{c}{GPQA Diamond} & \multicolumn{3}{c}{MATH500} & \multicolumn{3}{c}{GSM8K}\\
\cmidrule(lr){2-4}\cmidrule(lr){5-7}\cmidrule(l){8-10}
$\alpha$ & TR & E2E & Speedup & TR & E2E & Speedup & TR & E2E & Speedup\\
\midrule
Full-CoT & 0.00 & 313.7 & 1.00 & 0.00 & 180.8 & 1.00 & 0.00 & 74.4 & 1.00\\
0.01 & 1.10 & 311.0 & 1.01 & 3.61 & 174.8 & 1.03 & 4.13 & 71.5 & 1.04\\
0.02 & 10.30 & 282.2 & 1.11 & 9.26 & 164.7 & 1.10 & 17.31 & 61.7 & 1.20\\
0.03 & 29.39 & 221.9 & 1.41 & 17.97 & 149.2 & 1.21 & 33.94 & 49.4 & 1.51\\
0.05 & 45.66 & 170.5 & 1.84 & 29.35 & 128.8 & 1.40 & 47.33 & 39.4 & 1.89\\
\bottomrule
\end{tabular}
\end{table}

\subsection{Protocol of the mechanism analysis}
\label{app:mech-protocol}

The analyses of Section~\ref{sec:exp-mechanism} reuse the frozen reference
trajectories, checkpoints, stop-and-answer outcomes, grader, and generated-token
costs of the MATH-source experiments; no trajectory is regenerated.

\paragraph{Probes and data.}
StopHarm is the frozen MATH-source probe of Table~\ref{tab:main}. Correctness
keeps the features, architecture, loss, class weighting, optimizer, training
budget, checkpoints, confirmation rule, and seed of StopHarm and replaces the
labels with $U=1-Y^S$. Both probes are trained on the 1{,}400 MATH training questions, of
which 1{,}120 fit the probe and 280 select the epoch. Three further seeds (101,
202, and 303) each train a new StopHarm--Correctness pair. The held-out MATH pool
consists of the 700 calibration questions and MATH500 (1{,}200 questions); none
of them enters probe training or model selection.

\paragraph{States and separation.}
A checkpoint is in state CC, CW, WC, or WW according to the correctness of its
stopping answer and of the reference answer, in that order.
$\mathrm{AUC}_{H\mid U}$ is the AUROC for $H$ among checkpoints with $U=1$, which
compares WC with WW states, and $\mathrm{AUC}_U$ is the AUROC for $U$ over all
checkpoints. Position bins group checkpoints by their token index into
$[0,512)$, $[512,1024)$, $[1024,2048)$, $[2048,4096)$, and $[4096,\infty)$.

\paragraph{Frontier area and channels.}
For each score, the candidate thresholds are the 2{,}001 quantiles of its values
at eligible checkpoints, together with a threshold that never stops. Each
threshold is replayed with the model's frozen confirmation rule, which stops once
$k$ consecutive checkpoints at or beyond token position $t_{\min}$ have scores at
or below the threshold ($k/t_{\min}$ is $1/0$, $3/0$, and $2/256$ for Qwen3-4B,
DeepSeek-7B, and Qwen3-14B). The replay gives the empirical lost-correct rate (Lost) and the
generated-token reduction $\mathrm{TR}$ on the evaluation set, and the frontier
$\mathrm{TR}^*(x)=\max\{\mathrm{TR}(\theta):\mathrm{Lost}(\theta)\le x\}$ is
averaged over 101 equally spaced values of $x\in[0,5\%]$. At each frontier point,
the reduction splits by the reference outcome of each question into the
harm-free channel (YF0, $Y^F=0$) and the reference-correct channel (YF1,
$Y^F=1$); both are normalized by the Full-CoT tokens of the evaluation set and
add up to the total. Sweeping thresholds on the evaluation set compares score
orderings at matched realized risk; deployed operating points are certified as in
Section~\ref{sec:cert}. The harm-free ceiling is the reduction obtained when every
reference-failed run stops at the cheapest checkpoint that its confirmation rule
allows.

\paragraph{Label dose and controls.}
Starting from the Correctness labels, the currently wrong rows of a random
fraction $p\in\{0.25,0.5,0.75\}$ of the reference-failed training questions, all
of which are WW rows, are relabeled $0$. Each $p$ uses two independent draws of
questions, and $p=1$ reproduces the StopHarm probe bit for bit. The random-flip
control (RF) relabels as many positive rows as $p=1$, drawn without regard to
their state. The class-weight control (CW) keeps the Correctness labels and
multiplies the positive-class weight in both loss terms by the ratio of
$H$-positive to $U$-positive training rows. All other settings, including the
seed, stay fixed.

\paragraph{Cross-fitting.}
The 2{,}600 MATH-source questions (training, calibration, and MATH500) are split
into two halves of 1{,}300 questions (1{,}040 for fitting and 260 for selection)
that train and evaluate each other, over three random partitions. Each question
is scored only by probes that have not seen it, and each estimate averages the
six held-out half statistics. This preregistered confirmatory test is the one
analysis whose training pool includes MATH500 questions.

\paragraph{Finite mappings.}
Let $Q$ collect the scores of the Correctness, Consistency, and Last-switch probes
(Section~\ref{sec:exp-controlled}) and $q$ denote the StopHarm score. On the 280
selection questions of the training split, we fit mappings $g_Q(Q)$ and
$g_{Q,q}(Q,q)$ that predict $H$, choosing between $L_2$-regularized logistic
regression and gradient-boosted trees of depth at most two by three-fold
cross-validation over questions. The frozen mappings are evaluated on MATH500,
GSM8K, and GPQA Diamond by the log loss for $H$ pooled over checkpoints, with
intervals from a question-level paired bootstrap.

\paragraph{Reasoning trajectory.}
In a reference-correct run with last currently wrong checkpoint $r^*$, a
currently wrong checkpoint $r$ lies $r^*+1-r$ checkpoints before the final
correction. WC checkpoints at each distance are compared with WW checkpoints from
the same position bin, and the AUROCs are averaged over bins with weights
proportional to the WC checkpoints. A WW state is \emph{locked} when its stopping
answer is equivalent to the final reference answer.

\paragraph{Robustness families.}
Figure~\ref{fig:mech-robust} collects the harm-free gain over eight families:
four training seeds; logit averages over one to four seeds, averaged over all seed
subsets of each size; cross-fitting; four evaluation sets (the held-out MATH pool,
its two parts, and GSM8K); twelve input-feature variants, namely the full features
and eleven variants that remove the hidden state, all scalars, one scalar, or a
group of features, each trained with $H$ and compared with the same Correctness
probe; a logistic-regression probe trained with $H$; eight confirmation rules
($k=1,\dots,5$, two exponential smoothings of the logit, and the mean of the last
three logits), applied to both scores; and three stopping boundaries, namely a
constant threshold on the raw score, a constant threshold on an isotonically
calibrated risk, and a threshold on the calibrated risk divided by the remaining
budget fraction $(13000-n_t)/13000$. As in the main analysis, thresholds are
swept on the evaluation set.

\paragraph{Statistics.}
Intervals are question-level bootstrap 95\% intervals with 2{,}000 resamples,
stratified by source on the held-out MATH pool; the three models share resampling
weights, and pooled estimates resample questions jointly across models. The
preregistered primary endpoints, the harm-free gain of the frozen probes and the
slope of the harm-free frontier area in $p$, are Holm-corrected over the three
models, and cross-fitting provides the preregistered confirmatory test of the
total frontier area.

\subsection{Additional mechanism results}
\label{app:mech-results}

Tables~\ref{tab:mech-info}--\ref{tab:mech-certified} list the values plotted in
Figure~\ref{fig:mechanism} and cited in Section~\ref{sec:exp-mechanism}.
Differences are StopHarm minus Correctness unless noted otherwise, and brackets
are 95\% intervals.

\paragraph{Separation.}
Table~\ref{tab:mech-info} gives the values of Figure~\ref{fig:mechanism}a. For
Qwen3-4B, DeepSeek-7B, and Qwen3-14B, StopHarm raises $\mathrm{AUC}_{H\mid U}$
from 0.579, 0.504, and 0.634 for Correctness by 0.145, 0.214, and 0.076, whereas
Correctness predicts the current error better by 0.037, 0.067, and 0.033. The
gain in $\mathrm{AUC}_{H\mid U}$ holds for every training seed; under lenient
grading, which also accepts answers semantically equivalent to the ground-truth
answer; under cross-fitting on 2{,}600 questions (0.126 [0.113, 0.138] pooled
over models); and in every position bin, including the first 512 reasoning
tokens (Table~\ref{tab:mech-info-robust}). Adding the StopHarm score to a
mapping of the three proxy scores lowers the held-out log loss for $H$ on
MATH500 and on both transfer benchmarks (Table~\ref{tab:mech-mapping}).

\paragraph{Label dose.}
Table~\ref{tab:mech-dose} gives the values of Figure~\ref{fig:mechanism}b, which
plots differences from $p=0$. The slopes in $p$ are 0.144, 0.208, and 0.073 for
$\mathrm{AUC}_{H\mid U}$ and 0.79, 1.53, and 0.48~pp for the harm-free frontier
area. The RF and CW controls stay within 0.02 of $p=0$ in
$\mathrm{AUC}_{H\mid U}$ and within 0.23~pp in the harm-free frontier area, and
StopHarm exceeds RF in the harm-free channel by 0.56, 1.72, and 0.52~pp.

\paragraph{Channels.}
Table~\ref{tab:mech-channels} gives the values of Figure~\ref{fig:mechanism}c
together with the cross-fitted estimates. For the frozen probes, the harm-free
gain is 0.79, 1.62, and 0.55~pp, so StopHarm saves 1.7, 3.1, and 1.5 times as
many tokens as Correctness on reference-failed runs. Across the four seeds, the
standard deviation of the gain is 0.09--0.23~pp in the harm-free channel and
1.40--1.60~pp in the reference-correct channel. The reference-correct gain
averages 0.07 [$-1.08$, 1.21]~pp over seeds and models and is 1.48
[0.72, 2.16]~pp under cross-fitting.

\begin{figure}[t]
\centering
\includegraphics[width=\textwidth]{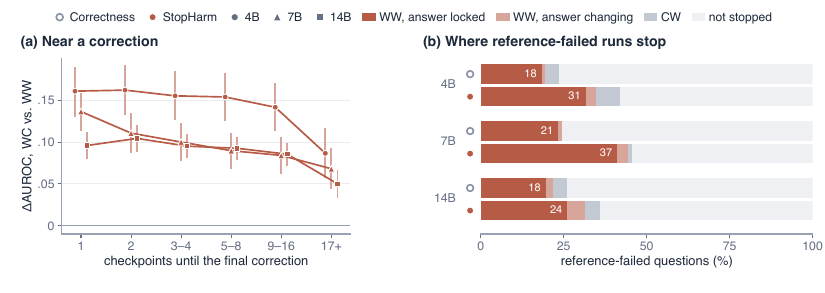}
\caption{StopHarm along the reasoning trajectory on the held-out MATH pool.
\textbf{(a)} Gain in AUROC for separating WC from WW states within the same
position bin, by the number of checkpoints before the reasoning finally corrects
its answer; bars are 95\% intervals. \textbf{(b)} Stopping state of
reference-failed questions at the frontier point with empirical Lost at most
2\%; numbers count the questions stopped at locked WW states.}
\label{fig:mech-process}
\end{figure}

\paragraph{Along the reasoning trajectory.}
StopHarm's gain in separating WC from WW states is largest one to two checkpoints
before the reasoning finally corrects its answer
(Figure~\ref{fig:mech-process}a; 18 of 18 intervals above zero), where
Correctness ranks WC states as safer than WW states (AUROC 0.39--0.44). At the
frontier point with empirical Lost at most 2\%, StopHarm stops more
reference-failed runs than Correctness, mostly at WW states whose answer is
already locked (31, 37, and 24 runs, against 18, 21, and 18;
Figure~\ref{fig:mech-process}b).

\begin{figure}[t]
\centering
\includegraphics[width=\textwidth]{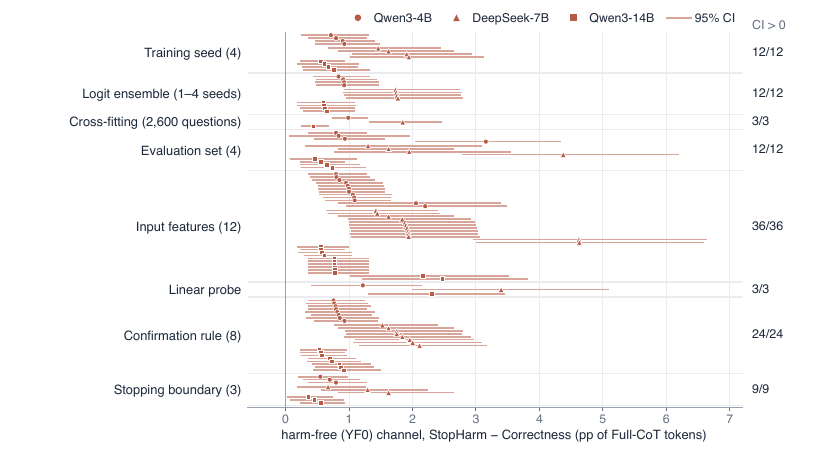}
\caption{Harm-free gain under eight families of perturbations
(Appendix~\ref{app:mech-protocol}). Each point is one estimate with its 95\%
interval; the right column counts intervals above zero.}
\label{fig:mech-robust}
\end{figure}

\paragraph{Robustness and certified operating points.}
All 111 estimates of the harm-free gain in Figure~\ref{fig:mech-robust} are
positive, with 95\% intervals above zero. Table~\ref{tab:mech-certified} gives
the values of Figure~\ref{fig:mechanism}d: at the certified operating points,
StopHarm saves more tokens on reference-failed runs than Correctness for all
nine model--benchmark pairs.

\begin{table}[t]
\caption{Values in Figure~\ref{fig:mechanism}a: separation among currently wrong
checkpoints and prediction of the current error on MATH500. Rows is the number
of currently wrong checkpoints, with WW states in parentheses.}
\label{tab:mech-info}
\centering
\scriptsize
\setlength{\tabcolsep}{4pt}
\begin{tabular}{@{}lccccccc@{}}
\toprule
& & \multicolumn{3}{c}{$\mathrm{AUC}_{H\mid U}$ (WC vs.\ WW)} &
\multicolumn{3}{c}{$\mathrm{AUC}_U$ (current error)}\\
\cmidrule(lr){3-5}\cmidrule(l){6-8}
Model & Rows (WW) & Correctness & StopHarm & $\Delta$ & Correctness & StopHarm & $\Delta$\\
\midrule
Qwen3-4B & 20{,}833 (5{,}941) & 0.579 & 0.724 & +0.145 [0.096, 0.193] & 0.831 & 0.794 & $-$0.037 [$-$0.056, $-$0.019]\\
DeepSeek-7B & 25{,}503 (9{,}177) & 0.504 & 0.718 & +0.214 [0.160, 0.267] & 0.776 & 0.709 & $-$0.067 [$-$0.100, $-$0.032]\\
Qwen3-14B & 19{,}043 (6{,}197) & 0.634 & 0.710 & +0.076 [0.052, 0.101] & 0.831 & 0.798 & $-$0.033 [$-$0.045, $-$0.021]\\
\bottomrule
\end{tabular}
\end{table}

\begin{table}[t]
\caption{Robustness of the separation gain $\Delta\mathrm{AUC}_{H\mid U}$. Each
seed pairs the two probes trained with that seed. Lenient grading relabels
7{,}915, 14, and 6{,}211 checkpoints of the held-out MATH pool. Pooled over
models, the cross-fitted gain is 0.126 [0.113, 0.138].}
\label{tab:mech-info-robust}
\centering
\scriptsize
\begin{tabular}{@{}llccc@{}}
\toprule
Evaluation & Condition & Qwen3-4B & DeepSeek-7B & Qwen3-14B\\
\midrule
MATH500 & Original seed (Table~\ref{tab:mech-info}) & +0.145 [0.096, 0.193] & +0.214 [0.160, 0.267] & +0.076 [0.052, 0.101]\\
MATH500 & Seed 101 & +0.140 [0.093, 0.186] & +0.196 [0.147, 0.244] & +0.077 [0.051, 0.103]\\
MATH500 & Seed 202 & +0.149 [0.100, 0.197] & +0.193 [0.148, 0.236] & +0.078 [0.051, 0.103]\\
MATH500 & Seed 303 & +0.139 [0.092, 0.186] & +0.209 [0.158, 0.259] & +0.083 [0.057, 0.109]\\
MATH500 & Lenient grading & +0.124 [0.073, 0.176] & +0.214 [0.160, 0.267] & +0.060 [0.036, 0.084]\\
\midrule
2{,}600 questions & Cross-fitting & +0.121 [0.104, 0.137] & +0.169 [0.151, 0.186] & +0.088 [0.074, 0.101]\\
\midrule
\multirow{5}{*}{\shortstack[l]{Held-out MATH,\\token position}} & $[0,512)$ & +0.091 [0.055, 0.127] & +0.065 [0.029, 0.100] & +0.067 [0.048, 0.089]\\
 & $[512,1024)$ & +0.070 [0.031, 0.116] & +0.065 [0.034, 0.097] & +0.048 [0.029, 0.066]\\
 & $[1024,2048)$ & +0.075 [0.043, 0.110] & +0.051 [0.028, 0.077] & +0.050 [0.033, 0.066]\\
 & $[2048,4096)$ & +0.115 [0.078, 0.152] & +0.073 [0.037, 0.111] & +0.074 [0.051, 0.098]\\
 & $\ge 4096$ & +0.163 [0.113, 0.214] & +0.127 [0.076, 0.187] & +0.068 [0.033, 0.103]\\
\bottomrule
\end{tabular}
\end{table}

\begin{table}[t]
\caption{Information beyond three proxy scores: reduction in held-out log loss
for $H$, $\mathrm{LL}(g_Q)-\mathrm{LL}(g_{Q,q})$, when the StopHarm score $q$ is
added to a mapping of the Correctness, Consistency, and Last-switch scores $Q$.
The mappings are fit on MATH training questions only.}
\label{tab:mech-mapping}
\centering
\scriptsize
\begin{tabular}{@{}lccc@{}}
\toprule
Test set & Qwen3-4B & DeepSeek-7B & Qwen3-14B\\
\midrule
MATH500 & +0.0182 [0.0066, 0.0295] & +0.0171 [0.0064, 0.0272] & +0.0105 [0.0007, 0.0208]\\
GSM8K & +0.0576 [0.0479, 0.0673] & +0.0128 [0.0088, 0.0165] & +0.0323 [0.0272, 0.0372]\\
GPQA Diamond & +0.0794 [0.0386, 0.1140] & +0.0545 [0.0419, 0.0675] & +0.0340 [0.0120, 0.0531]\\
\bottomrule
\end{tabular}
\end{table}

\begin{table}[t]
\caption{Values in Figure~\ref{fig:mechanism}b: $\mathrm{AUC}_{H\mid U}$ on
MATH500 and the harm-free frontier area on the held-out MATH pool (pp) for each
set of training labels. Intermediate doses list both subset draws.}
\label{tab:mech-dose}
\centering
\scriptsize
\setlength{\tabcolsep}{4pt}
\begin{tabular}{@{}lcccccc@{}}
\toprule
& \multicolumn{3}{c}{$\mathrm{AUC}_{H\mid U}$} &
\multicolumn{3}{c}{Harm-free frontier area (pp)}\\
\cmidrule(lr){2-4}\cmidrule(l){5-7}
Training labels & Qwen3-4B & DeepSeek-7B & Qwen3-14B & Qwen3-4B & DeepSeek-7B & Qwen3-14B\\
\midrule
$p=0$ (Correctness) & 0.579 & 0.504 & 0.634 & 1.13 & 0.78 & 1.16\\
$p=0.25$ & 0.629 / 0.636 & 0.607 / 0.582 & 0.655 / 0.667 & 1.15 / 1.29 & 1.22 / 1.00 & 1.38 / 1.42\\
$p=0.5$ & 0.664 / 0.676 & 0.673 / 0.652 & 0.671 / 0.684 & 1.51 / 1.33 & 1.54 / 1.07 & 1.47 / 1.42\\
$p=0.75$ & 0.689 / 0.719 & 0.693 / 0.693 & 0.694 / 0.695 & 1.42 / 1.79 & 1.85 / 1.71 & 1.49 / 1.64\\
$p=1$ (StopHarm) & 0.724 & 0.718 & 0.710 & 1.93 & 2.40 & 1.72\\
\midrule
Random flip (RF) & 0.595 & 0.523 & 0.639 & 1.36 & 0.68 & 1.20\\
Class weight (CW) & 0.582 & 0.515 & 0.630 & 1.09 & 0.55 & 1.17\\
\midrule
Slope in $p$ & +0.144 & +0.208 & +0.073 & +0.79 & +1.53 & +0.48\\
\quad 95\% interval & [0.098, 0.190] & [0.153, 0.263] & [0.050, 0.096] & [0.40, 1.27] & [0.69, 2.56] & [0.19, 0.83]\\
StopHarm $-$ RF & -- & -- & -- & +0.56 & +1.72 & +0.52\\
\quad 95\% interval & -- & -- & -- & [0.13, 1.08] & [0.88, 2.81] & [0.09, 1.01]\\
\bottomrule
\end{tabular}
\end{table}

\begin{table}[t]
\caption{Values in Figure~\ref{fig:mechanism}c: frontier-area differences on the
held-out MATH pool (pp, $x\in[0,5\%]$) and the cross-fitted estimates on 2{,}600
questions. Pooled estimates resample questions jointly across models.}
\label{tab:mech-channels}
\centering
\scriptsize
\setlength{\tabcolsep}{4pt}
\begin{tabular}{@{}lcccc@{}}
\toprule
Estimate & Qwen3-4B & DeepSeek-7B & Qwen3-14B & Pooled\\
\midrule
\multicolumn{5}{@{}l}{\emph{Harm-free channel (YF0)}}\\
\quad Original seed (frozen StopHarm) & +0.79 [0.36, 1.29] & +1.62 [0.82, 2.66] & +0.55 [0.23, 0.94] & --\\
\quad Seed 101 & +0.90 [0.46, 1.40] & +1.46 [0.68, 2.44] & +0.67 [0.26, 1.14] & --\\
\quad Seed 202 & +0.93 [0.47, 1.49] & +1.91 [1.05, 2.94] & +0.76 [0.27, 1.33] & --\\
\quad Seed 303 & +0.71 [0.24, 1.31] & +1.94 [1.02, 3.13] & +0.61 [0.18, 1.15] & --\\
\quad Mean over the four seeds & +0.83 [0.43, 1.33] & +1.73 [0.92, 2.74] & +0.65 [0.28, 1.10] & +1.07 [0.67, 1.55]\\
\quad Standard deviation over seeds & 0.10 & 0.23 & 0.09 & --\\
\quad Cross-fitting (2{,}600 questions) & +0.99 [0.73, 1.30] & +1.85 [1.32, 2.46] & +0.43 [0.24, 0.68] & +1.09 [0.85, 1.38]\\
\multicolumn{5}{@{}l}{\emph{Reference-correct channel (YF1)}}\\
\quad Original seed (frozen StopHarm) & +1.86 [$-$0.06, 3.93] & $-$1.45 [$-$3.58, 0.79] & +2.03 [0.12, 3.96] & --\\
\quad Seed 101 & +1.91 [$-$0.14, 4.02] & $-$1.99 [$-$4.20, 0.21] & +0.70 [$-$0.91, 2.28] & --\\
\quad Seed 202 & +0.69 [$-$1.83, 3.06] & +1.40 [$-$0.59, 3.26] & $-$1.38 [$-$3.42, 0.90] & --\\
\quad Seed 303 & $-$1.27 [$-$3.67, 1.17] & $-$1.88 [$-$4.12, 0.38] & +0.26 [$-$1.56, 2.20] & --\\
\quad Mean over the four seeds & +0.80 [$-$1.04, 2.65] & $-$0.98 [$-$2.85, 0.90] & +0.40 [$-$1.11, 2.04] & +0.07 [$-$1.08, 1.21]\\
\quad Standard deviation over seeds & 1.49 & 1.60 & 1.40 & --\\
\quad Cross-fitting (2{,}600 questions) & +3.40 [2.19, 4.56] & +0.70 [$-$0.32, 1.67] & +0.33 [$-$0.78, 1.30] & +1.48 [0.72, 2.16]\\
\multicolumn{5}{@{}l}{\emph{Total}}\\
\quad Mean over the four seeds & +1.63 [$-$0.39, 3.67] & +0.75 [$-$1.53, 3.16] & +1.05 [$-$0.65, 2.89] & +1.15 [$-$0.16, 2.48]\\
\quad Cross-fitting (2{,}600 questions) & +4.39 [3.03, 5.69] & +2.54 [1.23, 3.76] & +0.76 [$-$0.40, 1.88] & +2.56 [1.72, 3.39]\\
\bottomrule
\end{tabular}
\end{table}

\begin{table}[t]
\caption{Values in Figure~\ref{fig:mechanism}d: token reduction on
reference-failed runs at the certified operating points and the harm-free
ceiling (\% of Full-CoT tokens).}
\label{tab:mech-certified}
\centering
\scriptsize
\begin{tabular}{@{}llccc@{}}
\toprule
Benchmark & Model & Harm-free ceiling & Correctness & StopHarm\\
\midrule
GSM8K & Qwen3-4B & 13.4 & 2.3 & 7.6\\
 & DeepSeek-7B & 14.4 & 5.5 & 8.4\\
 & Qwen3-14B & 8.2 & 0.6 & 3.8\\
\midrule
MATH500 & Qwen3-4B & 14.8 & 1.1 & 1.8\\
 & DeepSeek-7B & 17.1 & 1.0 & 4.7\\
 & Qwen3-14B & 15.1 & 0.2 & 1.6\\
\midrule
GPQA Diamond & Qwen3-4B & 50.3 & 2.2 & 18.4\\
 & DeepSeek-7B & 68.7 & 2.9 & 27.2\\
 & Qwen3-14B & 42.1 & 2.6 & 22.5\\
\bottomrule
\end{tabular}
\end{table}

\begingroup
\subsection{MATH500 under an updated grader}
\label{app:exp-grading}

The updated grader adds a symbolic-equivalence check to the MATH500
comparison, and we manually verified every answer whose label it changes. The
other four benchmarks are graded identically under both graders.

\paragraph{Regrading with stopping decisions fixed.}
Regrading the Qwen policies of Table~\ref{tab:main} without changing any
stopping decision raises Full-CoT accuracy by 1.0 and 1.4 points but StopHarm
accuracy by 2.4 points on both models, which reduces its loss from 2.6 to 1.2
points on Qwen3-4B and from 4.0 to 3.0 points on Qwen3-14B. Of the 15 and 22
answers counted as lost, 5 and 6 are equivalent to the reference:
early-stopped answers are more often written as decimals or plain-text
fractions, which the original comparison rejects.

\paragraph{Retraining under the updated grader.}
We relabel the MATH training and calibration questions with the updated grader
and retrain and recalibrate all three methods with their original recipes
(Table~\ref{tab:grading}). The lost-correct rates of StopHarm on MATH500 are
3.8\%, 2.2\%, and 3.0\% for Qwen3-4B, DeepSeek-7B, and Qwen3-14B, all below
$\alpha=0.05$. StopHarm lies on the loss--TR Pareto frontier of the three
methods for every model: it has the smallest loss on DeepSeek-7B and
Qwen3-14B and the largest TR on Qwen3-4B. At the same $\alpha$, its TR on the
Qwen models rises from 24.50\% and 29.35\% to 36.12\% and 34.42\%. Applied
directly to GSM8K, the retrained StopHarm keeps the loss
below 1 point (0.5--0.7 points in Table~\ref{tab:main}) at 46.43--66.30\% TR,
the largest TR on both Qwen models.

\begin{table}[t]
\caption{MATH500 and GSM8K under the updated grader. Loss is the accuracy
loss relative to Full-CoT (points); TR is token reduction (\%). The
Table~\ref{tab:main} columns use the original grader; Updated retrains and
recalibrates every method under the updated grader. Under the updated grader,
Full-CoT accuracy on MATH500 is 92.8\%, 94.6\%, and 93.2\% for Qwen3-4B,
DeepSeek-7B, and Qwen3-14B (91.8\%, 92.4\%, and 91.8\% in
Table~\ref{tab:main}).}
\label{tab:grading}
\centering
\small
\setlength{\tabcolsep}{5pt}
\begin{tabular}{@{}llrrrrrr@{}}
\toprule
 & & \multicolumn{4}{c}{MATH500} & \multicolumn{2}{c}{GSM8K} \\
\cmidrule(lr){3-6}\cmidrule(l){7-8}
 & & \multicolumn{2}{c}{Table~\ref{tab:main}} & \multicolumn{2}{c}{Updated}
 & \multicolumn{2}{c}{Updated} \\
\cmidrule(lr){3-4}\cmidrule(lr){5-6}\cmidrule(l){7-8}
Model & Method & Loss & TR & Loss & TR & Loss & TR \\
\midrule
\multirow{3}{*}{Qwen3-4B}
 & StopHarm & 2.6 & 24.50 & 2.8 & 36.12 & 0.91 & 66.30 \\
 & LYNX     & 3.0 & 33.51 & 3.6 & 32.68 & 0.15 & 23.45 \\
 & BLADE    & 3.0 & 32.90 & 2.6 & 31.02 & 2.20 & 54.58 \\
\midrule
\multirow{3}{*}{DeepSeek-7B}
 & StopHarm & 5.4 & 33.95 & 2.2 & 26.73 & 0.23 & 46.43 \\
 & LYNX     & 6.0 & 28.22 & 3.6 & 30.82 & 0.76 & 41.02 \\
 & BLADE    & 5.4 & 27.14 & 4.8 & 45.38 & 0.68 & 52.24 \\
\midrule
\multirow{3}{*}{Qwen3-14B}
 & StopHarm & 4.0 & 29.35 & 2.6 & 34.42 & 0.91 & 53.43 \\
 & LYNX     & 3.8 & 37.39 & 2.8 & 31.72 & 0.30 & 15.01 \\
 & BLADE    & 1.6 & 32.89 & 3.8 & 35.06 & 0.61 & 23.48 \\
\bottomrule
\end{tabular}
\end{table}
\par\endgroup

\begingroup
\subsection{Offline preparation cost}
\label{app:exp-offline}

StopHarm keeps the reasoning model frozen and needs no external annotator.
Its offline cost is a one-time preparation of under 10 GPU hours per model on
a single GPU (Table~\ref{tab:offline}). Because each request saves the mean
Full-CoT output times the mean token reduction, deployment recovers this cost
after 3{,}296--6{,}249 requests. One probe serves all five benchmarks of
Table~\ref{tab:main}, so requests from every task count toward break-even.

\begin{table}[t]
\caption{One-time offline preparation cost. Preparation generates one full
reference trajectory and one forced answer per checkpoint for 1{,}400
training and 700 calibration questions. TR and Full-CoT output are means over
the five benchmarks of Table~\ref{tab:main}. Break-even is
$\lceil\text{prep.\ tokens}/(\text{output}\times\text{TR})\rceil$, computed
from unrounded values.}
\label{tab:offline}
\centering
\small
\setlength{\tabcolsep}{5pt}
\begin{tabular}{@{}lrrrrr@{}}
\toprule
Model & Prep.\ tokens & GPU hours & TR (\%) & Output (tokens/request)
 & Break-even (requests) \\
\midrule
Qwen3-4B    & 11.7M & 4.35 & 25.38 & 7{,}409.80 & 6{,}249 \\
DeepSeek-7B &  7.8M & 3.97 & 38.33 & 6{,}178.04 & 3{,}296 \\
Qwen3-14B   & 10.0M & 9.89 & 26.71 & 7{,}079.62 & 5{,}319 \\
\bottomrule
\end{tabular}
\end{table}

\paragraph{Comparison with related work.}
StopHarm uses the same offline data as LYNX \citep{akgül2025lynx}. JET \citep{han2026thoughtenough},
ShorterBetter \citep{yi2025shorterbetter}, and AnytimeReasoner
\citep{qi2025anytime} train on 14K--40K problems, and ShorterBetter,
AnytimeReasoner, and TERMINATOR \citep{nagle2026terminatorlearningoptimalexit}
report about 64, 240, and 1{,}416 GPU hours on various GPUs.

\paragraph{Halving the data.}
With half the questions (700 training and 350 calibration), preparation
tokens fall by about 50\%, while StopHarm reduces inference tokens by
15.5--17.2\% at an average accuracy loss of at most 1.5 points
(Table~\ref{tab:offline-data}).

\begin{table}[t]
\caption{StopHarm with fewer training and calibration questions. Saved is the
reduction in preparation tokens relative to $1{,}400+700$ questions; TR and
accuracy loss relative to Full-CoT are means over the five benchmarks of
Table~\ref{tab:main}.}
\label{tab:offline-data}
\centering
\small
\setlength{\tabcolsep}{5pt}
\begin{tabular}{@{}llrrr@{}}
\toprule
Model & Train + cal.\ questions & Saved (\%) & TR (\%) & Accuracy loss (points) \\
\midrule
\multirow{3}{*}{Qwen3-4B}
 & $1{,}400+700$ & --    & 25.38 & 0.27 \\
 & $700+700$     & 38.87 & 18.58 & 0.49 \\
 & $700+350$     & 50.98 & 15.54 & 0.34 \\
\midrule
\multirow{3}{*}{Qwen3-14B}
 & $1{,}400+700$ & --    & 26.71 & 0.73 \\
 & $700+700$     & 37.07 & 19.21 & 1.26 \\
 & $700+350$     & 50.43 & 17.21 & 1.46 \\
\bottomrule
\end{tabular}
\end{table}
\par\endgroup

\begingroup
\subsection{Serving under continuous batching}
\label{app:exp-batching}

Continuous batching schedules computation across requests, whereas StopHarm
shortens each request and frees its slot for queued ones, so the two are
complementary. The probe reuses decoding features and generates no extra
answers.

\paragraph{Protocol.}
We serve Qwen3-4B on the full GSM8K test set (1{,}319 questions) with vLLM on
one NVIDIA L20 GPU. Both methods use the same configuration: at most 16
concurrent sequences, CUDA Graph, chunked prefill, and prefix caching. To
measure throughput, all requests are submitted at once. To measure latency,
requests arrive as a Poisson process at 0.5$\times$ and 0.9$\times$ the
Full-CoT throughput on a separate development workload. At the low rate
(0.157 requests/s), Full-CoT does not queue, which isolates per-request
savings; at the high rate (0.283 requests/s), it starts to queue, which adds
savings from freed slots. Latency runs from the scheduled arrival to the full
answer and includes queuing and probe decisions.

\paragraph{Results.}
Under saturation, 54--57\% fewer tokens per request more than double
throughput (Table~\ref{tab:batching}), and correct-answer throughput rises by
2.19--2.34$\times$. At the low rate, neither method queues, so the lower P95
latency comes from shorter generation alone. At the high rate, the mean wait
of Full-CoT rises to 7.46--15.10\,s, whereas that of StopHarm stays at
0.012\,s; the P95 latency of StopHarm barely changes from the low rate, so the
reduction widens to 61.4--68.1\%. Accuracy stays within 1.29 points of
Full-CoT, and the lost-correct rate is
1.36\% (18/1{,}319) under the reference protocol, below $\alpha=0.05$.

\begin{table}[t]
\caption{Serving Qwen3-4B on GSM8K under vLLM continuous batching. Ranges are
over three request sequences per load, and gains are paired by sequence.}
\label{tab:batching}
\centering
\small
\setlength{\tabcolsep}{5pt}
\begin{tabular}{@{}llrrr@{}}
\toprule
Load & Metric & Full-CoT & StopHarm & Paired gain \\
\midrule
Saturated & Throughput (requests/s) & 0.318--0.327 & 0.725--0.753
 & 2.21--2.37$\times$ \\
Low arrival rate & P95 latency (s) & 100.07--103.70 & 44.38--46.88
 & 53.1--57.2\% lower \\
High arrival rate & P95 latency (s) & 127.90--149.55 & 44.76--49.33
 & 61.4--68.1\% lower \\
\bottomrule
\end{tabular}
\end{table}
\par\endgroup

\begingroup
\subsection{LearnStop under two checkpoint settings}
\label{app:exp-learnstop}

LearnStop \citep{dong2026learnstop} shares StopHarm's MATH training and
calibration splits (1{,}400 and 700 questions), test questions, reference
trajectories, and grader. We train and calibrate it separately under two
checkpoint settings: its own sparse grid, which uses few trial answers, and
the paragraph checkpoints of StopHarm. Its cost includes all trial-answer
generations (Table~\ref{tab:learnstop}).

\paragraph{Results.}
On MATH500, StopHarm attains higher accuracy, a lower lost-correct rate, and a
larger token reduction than LearnStop under both settings for all three
models. On DeepSeek-7B, it saves more tokens than sparse-grid LearnStop on four
of five benchmarks (e.g., 30.9\% and 34.4\% versus 9.7\% and 4.2\% on AIME 2024
and AIME 2025, with accuracy within one problem); on GSM8K, it gives up 2.5
points of token reduction for 2.5 points higher accuracy and a lower
lost-correct rate (1.2\% versus 3.9\%).

\paragraph{Paragraph checkpoints.}
LearnStop must generate a trial answer at every check, whereas StopHarm reads
the hidden states and statistics of normal decoding and answers only once it
stops. At paragraph granularity, LearnStop therefore costs 34.2--69.0\% more
than Full-CoT on both AIME benchmarks for all three models; on
DeepSeek-7B/AIME 2025, its average number of trial answers grows from 9.1
under the sparse grid to 334.5.

\begin{table}[t]
\caption{LearnStop under its sparse grid and under the paragraph checkpoints
of StopHarm. Each cell is accuracy / lost-correct rate / token reduction
(\%); the lost-correct rate is over all test questions, and a negative token
reduction means a higher cost than Full-CoT.}
\label{tab:learnstop}
\centering
\footnotesize
\setlength{\tabcolsep}{3pt}
\begin{tabular}{@{}lrrrrr@{}}
\toprule
Method & MATH500 & GSM8K & AIME 2024 & AIME 2025 & GPQA Diamond \\
\midrule
\multicolumn{6}{@{}l}{\textit{Qwen3-4B}} \\
StopHarm & 89.2/3.0/24.5 & 93.8/1.2/55.7 & 60.0/0.0/6.8 & 53.3/0.0/5.9 & 58.1/3.5/34.1 \\
LearnStop, sparse & 86.0/6.4/18.5 & 93.6/1.1/18.7 & 56.7/3.3/3.4 & 53.3/0.0/1.6 & 42.9/18.7/74.8 \\
LearnStop, paragraph & 86.2/6.4/$-$19.2 & 92.5/2.2/$-$5.9 & 56.7/3.3/$-$69.0 & 56.7/0.0/$-$61.2 & 39.9/23.7/84.1 \\
\midrule
\multicolumn{6}{@{}l}{\textit{DeepSeek-7B}} \\
StopHarm & 87.0/5.6/34.0 & 91.1/1.2/54.3 & 46.7/3.3/30.9 & 36.7/3.3/34.4 & 49.5/6.1/38.1 \\
LearnStop, sparse & 85.6/7.2/30.6 & 88.6/3.9/56.8 & 50.0/0.0/9.7 & 36.7/3.3/4.2 & 42.4/5.1/27.2 \\
LearnStop, paragraph & 85.0/7.8/$-$5.8 & 87.6/4.9/47.7 & 50.0/0.0/$-$57.3 & 40.0/0.0/$-$66.0 & 42.9/3.0/$-$7.9 \\
\midrule
\multicolumn{6}{@{}l}{\textit{Qwen3-14B}} \\
StopHarm & 87.8/4.4/29.3 & 95.5/0.8/47.3 & 66.7/0.0/6.3 & 60.0/0.0/4.9 & 64.6/5.1/45.7 \\
LearnStop, sparse & 85.0/7.2/29.2 & 95.5/0.8/26.9 & 56.7/10.0/15.4 & 60.0/0.0/5.2 & 49.5/18.7/69.6 \\
LearnStop, paragraph & 87.4/5.0/$-$5.1 & 95.7/0.6/10.8 & 60.0/6.7/$-$34.2 & 60.0/0.0/$-$43.5 & 53.0/15.2/62.7 \\
\bottomrule
\end{tabular}
\end{table}
\par\endgroup

\begingroup
\subsection{Threshold recertification on GSM8K and ARC-Challenge}
\label{app:exp-recert}

We keep the MATH-trained probe and certify only the threshold on 700 requests
of GSM8K or ARC-Challenge (Table~\ref{tab:recert}). With its own threshold,
the lost-correct rate stays below $\alpha$ in 15 of the 16 policies over the
two models, the two benchmarks, and $\alpha\in\{1,3,5,10\}\%$. At
$\alpha=0.05$, recertification brings Qwen3-4B/ARC below $\alpha$ while
saving 71.6\% of tokens, and adds 8--21 points of token reduction in the other
three cases. On GSM8K, the accuracy loss is 2.6 and 2.9 points for Qwen3-4B
and DeepSeek-7B, on par with MATH500. One training run thus serves both
tasks; only the threshold is task-specific.

\begin{table}[t]
\caption{Threshold recertification with the MATH-trained probe
($\alpha=0.05$). Each cell is lost-correct rate / token reduction (\%). The
MATH threshold is certified on MATH; the own threshold is certified on 700
requests of the target benchmark. Trajectories are generated afresh, so values
differ slightly from Table~\ref{tab:main}.}
\label{tab:recert}
\centering
\small
\setlength{\tabcolsep}{5pt}
\begin{tabular}{@{}llrr@{}}
\toprule
Model & Benchmark & MATH threshold & Own threshold \\
\midrule
\multirow{2}{*}{Qwen3-4B}
 & GSM8K         & 1.67 / 56.43 & 2.88 / 64.45 \\
 & ARC-Challenge & 5.38 / 80.32 & 4.27 / 71.59 \\
\midrule
\multirow{2}{*}{DeepSeek-7B}
 & GSM8K         & 1.29 / 46.98 & 3.56 / 62.36 \\
 & ARC-Challenge & 1.45 / 34.39 & 2.73 / 54.94 \\
\bottomrule
\end{tabular}
\end{table}
\par\endgroup

\clearpage

\section{Extended Related Work}
\label{app:related}

\subsection{Efficient reasoning and online stopping}

Efficient reasoning methods adapt computation at several levels. Length-aware
rewards and token budgets train generators to produce shorter chains
\citep{aggarwal2025l,hou2026thinkprune,xiang2025justthinkingefficientreasoning},
and compressed-chain fine-tuning transfers concise reasoning into the model
\citep{xia-etal-2025-tokenskip}. At inference time, adaptive self-consistency
controls the number of sampled solutions \citep{wang2023selfconsistency,li2024escape},
and certainty-based scheduling allocates computation across reasoning programs
\citep{fu2025efficiently}. Conditional computation varies recurrent processing
time \citep{graves2017adaptivecomputationtimerecurrent,banino2021pondernet} or
network depth through intermediate exits
\citep{Teerapittayanon2016BranchyNetFI,xin-etal-2020-deebert,NEURIPS2020_d4dd111a}.
Stopping a single reasoning trajectory adapts its remaining generation budget
as the solution develops. This setting is motivated by the coexistence of
redundant verification and useful correction: models frequently continue after
reaching an answer \citep{chen2025do,kang2025trymattersrevisitingrole}, while
additional reasoning can correct an earlier error or revise a correct answer
into an incorrect one
\citep{muennighoff2025s1simpletesttimescaling,caldarella2026thinkingpastanswerevaluating}.
The benefit of continuation therefore depends on the current state and the
outcome that further reasoning would deliver.

Online stopping signals make this evolving state observable through answer
confidence, convergence, and internal representations. DEER evaluates the
confidence of trial answers at reasoning transitions \citep{yang2026dynamic};
answer-consistency methods track agreement across successive prefixes
\citep{liu-wang-2025-answer,mao2026earlystoppingchainofthoughtslarge}; and
entropy-based methods monitor uncertainty in sampled answers or in the answer
distribution exposed by ending the thinking phase
\citep{laaouach2025haltcot,wang2026entropythinkreasoningmodel}.
PUMA uses a learned reasoning-step redundancy detector to identify candidate
exits and verifies them through trial-answer confidence and consistency
\citep{min2026stopreasoningconvergessemanticpreserving}.
Hidden-state read-outs provide another source of information: early reasoning
representations predict eventual correctness
\citep{david2025temporalpredictorsoutcomereasoning}, and semantic entropy probes
estimate uncertainty from a single forward pass
\citep{farquhar2024detecting,kossen2024semanticentropyprobesrobust}.
Acquiring these signals is part of the stopping cost. Trial-answer methods
decode auxiliary answers at inspected checkpoints, with costs that depend on
prefix reuse \citep{dong2026learnstop}. StopHarm reads hidden states and
statistics already produced by normal decoding; its answer-generation branch
is invoked when the policy stops. This makes the information learned by the
read-out central to the choice of which prefixes receive further computation.

\subsection{Supervision targets and risk-controlled stopping}

Learned stopping scores encode different properties of a reasoning prefix.
LYNX trains on the correctness of forced exits at self-doubt cues
\citep{akgül2025lynx}. BLADE expands checkpoint coverage and selects informative
layers, constructing prefix-sufficiency labels from repeated forced
completions: unanimously correct and unanimously incorrect completions provide
the positive and negative examples \citep{fu2026blade}. These objectives
identify prefixes from which the model can answer correctly. Other objectives
describe the evolution of the answer. Thought Calibration probes current
correctness, agreement with the maximum-budget answer, and reasoning novelty
\citep{wu2025thought}. The learned variant of answer convergence predicts
whether later prefix answers have stabilized \citep{liu-wang-2025-answer},
and TERMINATOR supervises the first position at which the trajectory logically
reaches its final answer \citep{nagle2026terminatorlearningoptimalexit}.
Future-outcome predictors estimate whether the completed chain will succeed
\citep{afzal2025knowingsayingllmrepresentations,zhang2026stopfailoperationalcapability}.
Outcome verifiers and process reward models similarly learn solution quality
or intermediate-step quality from final outcomes and step annotations
\citep{cobbe2021trainingverifierssolvemath,lightman2024lets,wang-etal-2024-math,setlur2025rewarding}.
Together, these supervision schemes expose correctness, progress, and future
success. The loss of a correct reference answer depends on how stopping and
reference outcomes occur jointly: an incorrect prefix answer may precede a
successful correction or an equally incorrect final answer. The two cases
have the same current-correctness label and different lost-correct losses.
Agreement and stability labels also record changes between incorrect answers,
and future-success labels specify the reference outcome.
Table~\ref{tab:related-compare} summarizes the signals, supervision, and
operating rules of representative methods.

Statistical risk control makes the loss associated with a stopping rule
explicit. Selective prediction studies the trade-off between coverage and
prediction risk \citep{1054406,JMLR:v11:el-yaniv10a,NIPS2017_4a8423d5}, and
Learn-then-Test and conformal risk control provide frameworks for selecting
prediction rules under specified losses
\citep{angelopoulos2022learntestcalibratingpredictive,angelopoulos2024conformal}.
Applications include calibrated language generation \citep{quach2024conformal}
and layer-wise exits that preserve full-model behavior \citep{3600270.3601539}.
For reasoning termination, Thought Calibration applies Learn-then-Test to the
stopping threshold using correctness- or consistency-based risk formulations
\citep{wu2025thought}, and LYNX uses split conformal calibration for its
forced-exit predictor \citep{akgül2025lynx}. Conformal Thinking calibrates upper
and lower thresholds for terminating confident or persistently uncertain
trajectories \citep{wang2026conformal}. Its upper-threshold loss counts
incorrect exits; its lower-threshold loss weights an exit by the fraction of
correct answers from the current checkpoint through the remaining trajectory.
These definitions attach risk to different aspects of termination: current
answer error, consistency with extended reasoning, and correctness available
along the remaining chain.

Lost-correct risk gives a direct link between early stopping and the accuracy
of a fixed reference process. LearnStop trains a logistic predictor of current
answer correctness from online trial-answer and prefix features, then selects
its threshold with a finite-grid upper confidence bound on request-level
lost-correct risk \citep{dong2026learnstop}. This risk bounds the net accuracy
decline relative to full reasoning. StopHarm uses the same protected event to
construct its training labels, pairing each stopping outcome with the
reference outcome of that trajectory. The label
$H_t=\mathbf{1}\{Y_t^S=0,Y^F=1\}$ separates prefixes whose continuation
recovers a correct reference answer from prefixes followed by an incorrect
reference answer. It also assigns zero harm to an already correct
stopping answer. This supervision brings both sources of low-harm stopping
opportunities into a single prediction task. At the realized stopping
checkpoint, the label equals the request's lost-correct loss
(Proposition~\ref{prop:exact}). StopHarm trains on that event at each checkpoint
and raises the lowest harmful scores within each training trajectory; its
independent calibration step certifies the resulting policy's request-level
loss. Supervision and certification consequently refer to the same protected
outcome at their respective checkpoint and policy levels.

The value of this supervision can be understood through the information that
a score retains for a decision. Proper scoring rules distinguish calibration
from refinement \citep{brocker2009reliability}, and grouping loss characterizes
risk heterogeneity among examples assigned the same score
\citep{kull2015novel,perezlebel2023beyond}.
For stopping, such heterogeneity arises when identical proxy scores merge
prefixes with different probabilities of losing a correct reference answer.
Theorem~\ref{thm:gap} establishes that this can occur even for Bayes-optimal
correctness, agreement, stability, and future-success scores taken together.
Decision-focused learning connects prediction quality to the decisions it
supports \citep{elmachtoub2022smart,agarwal2014surrogate,pmlr-v195-bao23a},
and OS-Pruner formulates stopping through a state-dependent continuation value
under an accuracy--length reward \citep{ehab2026ospruner}. For the local
risk--compute objective studied here, Theorems~\ref{thm:value}
and~\ref{thm:learned} characterize when retained stop-harm information changes
the optimal action and when a learned score realizes the resulting utility
gain despite prediction error. This connects the choice of supervision to
attainable computational savings under an explicit accuracy-protection
objective.

\begin{table}[p]
\caption{Online signals, supervision targets, and operating rules for
reasoning early stopping. Risk definitions are stated in the text; calibration
acts on the loss specified by each method.}
\label{tab:related-compare}
\centering
\footnotesize
\setlength{\tabcolsep}{4pt}
\begin{tabular}{@{}p{2.6cm}p{3.2cm}p{3.5cm}p{3.7cm}@{}}
\toprule
\raggedright Method & \raggedright Online signal & \raggedright Supervision target & \raggedright Operating rule / calibration objective\tabularnewline
\midrule
\raggedright DEER \citep{yang2026dynamic} & \raggedright Confidence of trial answers at reasoning transitions & \raggedright None (training-free) & \raggedright Confidence threshold\tabularnewline
\addlinespace[2pt]
\raggedright Answer convergence \citep{liu-wang-2025-answer} & \raggedright Trial-answer agreement; LSTM over hidden states & \raggedright Stability of later answers (learned variant) & \raggedright Agreement window; validated threshold\tabularnewline
\addlinespace[2pt]
\raggedright Thought Calibration \citep{wu2025thought} & \raggedright Linear probes on step representations & \raggedright Correctness; maximum-budget answer agreement; novelty & \raggedright Learn-then-Test on correctness- or consistency-based risk\tabularnewline
\addlinespace[2pt]
\raggedright LYNX \citep{akgül2025lynx} & \raggedright Hidden-state probe at self-doubt cues & \raggedright Correctness of forced exits & \raggedright Split conformal calibration of forced-exit predictions\tabularnewline
\addlinespace[2pt]
\raggedright BLADE \citep{fu2026blade} & \raggedright Selected-layer probe at sentence and self-doubt boundaries & \raggedright Prefix sufficiency from unanimous forced completions & \raggedright Calibrated thresholds; boundary-specific confirmation\tabularnewline
\addlinespace[2pt]
\raggedright TERMINATOR \citep{nagle2026terminatorlearningoptimalexit} & \raggedright Token-level hidden-state probe & \raggedright First logical arrival at the final answer & \raggedright Sliding-window majority vote\tabularnewline
\addlinespace[2pt]
\raggedright LearnStop \citep{dong2026learnstop} & \raggedright Trial-answer and prefix features & \raggedright Current-answer correctness & \raggedright Finite-grid upper confidence bound on lost-correct risk\tabularnewline
\addlinespace[2pt]
\raggedright Conformal Thinking \citep{wang2026conformal} & \raggedright Uncertainty signals & \raggedright Thresholds on given signals & \raggedright Upper/lower thresholds; wrong exits / remaining-chain correctness\tabularnewline
\addlinespace[2pt]
\raggedright OS-Pruner \citep{ehab2026ospruner} & \raggedright Stopping head on fine-tuned copies of final layers & \raggedright Expected accuracy--length reward over stopping times & \raggedright Length-penalty weight\tabularnewline
\addlinespace[2pt]
\raggedright StopHarm & \raggedright MLP on normal-decoding states and statistics & \raggedright Stop harm at checkpoint and trajectory levels & \raggedright Fixed-sequence Learn-then-Test on request-level lost-correct risk\tabularnewline
\bottomrule
\end{tabular}
\end{table}

\section{Limitations and Future Work}

StopHarm is designed to preserve correct outcomes produced by a fixed reference inference procedure, and therefore defines risk relative to that reference rather than in terms of absolute correctness. This formulation explicitly distinguishes errors introduced by early stopping from errors already present in the reference trajectory, but also makes the resulting supervision dependent on the reference budget, decoding strategy, stop-and-answer protocol, and evaluation procedure. A natural extension is to consider stronger or adaptive reference procedures, as well as policies that jointly choose between stopping and verified fallback mechanisms. Such extensions would enlarge the set of computational actions available at inference time while preserving the same principle of supervising decisions with respect to the outcome being protected.

Our decision-value analysis characterizes the information retained by direct stop-harm supervision for stopping decisions under a fixed checkpoint distribution, while request-level certification controls the risk induced by the resulting sequential policy. These results do not, however, constitute a complete characterization of globally cost-optimal sequential inference. In particular, continuation changes not only the probability of future success, but also the distribution of subsequent stopping opportunities and their associated computational costs. Modeling these dependencies explicitly suggests a broader class of history-aware and cost-sensitive controllers that optimize over future computation rather than applying a checkpoint-wise threshold rule. Importantly, such extensions are compatible with the same protected-event formulation and need not alter the underlying supervision target.

The current implementation also incurs an offline preparation cost because it requires paired outcome generation and access to intermediate decoding representations. Appendix~\ref{app:exp-offline} quantifies this cost at under 10 GPU hours per model. More selective checkpoint annotation, trajectory reuse, and efficient branching could substantially reduce this overhead. At inference time, however, StopHarm relies only on causal features available from the ongoing decoding process and does not require evaluating counterfactual trial answers at each checkpoint. Finally, our main latency results use cost-matched trajectory replay under single-request execution, which isolates the savings attributable to early stopping. Appendix~\ref{app:exp-batching} measures throughput and tail latency under continuous batching; heterogeneous request mixes and production-scale concurrency remain to be evaluated.

\end{document}

%% file: math_commands.tex
\usepackage{amsmath,amsfonts,bm}

\def\eqref#1{equation~\ref{#1}}

\def\1{\bm{1}}

\DeclareMathAlphabet{\mathsfit}{\encodingdefault}{\sfdefault}{m}{sl}
\SetMathAlphabet{\mathsfit}{bold}{\encodingdefault}{\sfdefault}{bx}{n}

\newcommand{\E}{\mathbb{E}}



%% file: authors.tex
\author{%
  \large\bfseries Jie Wang\textsuperscript{1}, Hongxiang Peng\textsuperscript{1},
  Longyi Liu\textsuperscript{1}, Gene Wen\textsuperscript{2},
  Yuxing Han\textsuperscript{1}\\[8pt]
  \normalfont\small \textsuperscript{1} Tsinghua University\qquad
  \textsuperscript{2} New York University%
}
\hypersetup{pdfauthor={Jie Wang, Hongxiang Peng, Longyi Liu, Gene Wen, Yuxing Han}}